\documentclass[letterpaper]{article}
\usepackage{aaai2027}
\usepackage[hyphens]{url}
\usepackage{graphicx}
\usepackage{natbib}
\usepackage{caption}
\usepackage{booktabs}
\usepackage{amsmath}
\usepackage{amssymb}
\usepackage{algorithm}
\usepackage{algorithmic}
\usepackage{microtype}
\newcommand{\suppmpv}[2]{\ensuremath{#1_{\scriptscriptstyle\pm#2}}}

\newcommand{\method}{RACE}
\newcommand{\methodfull}{Residual Adaptive Continual Experts}
\newcommand{\benchmark}{\mbox{GenStream}}

\title{Online Continual AI-Generated Image Detection via Residual Expert Adaptation}
\author{
    Yabin Wang\textsuperscript{\rm 1}\equalcontrib,
    Jie Wang\textsuperscript{\rm 2}\equalcontrib,
    Xiaopeng Hong\textsuperscript{\rm 1}\corresponding,
    Kunhao Qiao\textsuperscript{\rm 1},
    Athanasios V. Vasilakos\textsuperscript{\rm 3,4}
}
\affiliations{
    \textsuperscript{\rm 1}Harbin Institute of Technology\qquad
    \textsuperscript{\rm 2}Nanyang Technological University\\
    \textsuperscript{\rm 3}Computer Science Center (National Supercomputer Center in Jinan),\\
    Qilu University of Technology (Shandong Academy of Sciences), Jinan, China\\
    \textsuperscript{\rm 4}Shandong Provincial Key Laboratory of Computing Power Internet and Service Computing,\\
    Shandong Fundamental Research Center for Computer Science, Jinan, China\\
    wang-yabin@outlook.com, wjiedou@gmail.com, hongxiaopeng@ieee.org, qkhao@outlook.com, th.vasilakos@gmail.com
}

\begin{document}
\microtypesetup{activate=false}
\makeatletter
\let\paperTitle\@title
\let\paperAuthors\@author
\makeatother

\begingroup
\maketitle
\endgroup
\pdfoutline goto page 1 {/Fit} {Main Paper}

\begin{abstract}
Continual learning is important for AI-generated image detectors as novel
generators proliferate. In real-world deployments, detectors
should be able to adapt online to a changing mix of images from different
generators, yet few continual detectors can do so. To study
boundary-free online continual AI-generated image detection, we introduce \benchmark{}, a large-scale benchmark that
covers 50 diverse generators and simulates blurry boundaries between
successive stages.
With only binary labels for supervision, the detector must decide when
and how to adapt effectively during a single pass over the stream.
We therefore propose {\method{} (\methodfull{})}, which continuously
tracks distribution shifts and incorporates emerging forensic cues through
residual expert adaptation. During online learning,
\method{} compares the forgery-discriminative
features from recent images with the active expert's reference distribution.
When a persistent shift is detected, \method{} automatically creates and
trains a lightweight residual expert to correct the predictions of the
frozen base detector. At inference, stored expert feature
signatures route images to compatible experts without generator identities.
Experiments show that \method{} improves Final AP over the strongest continual
baseline by up to 6.29 points, while retaining only a small replay buffer
and incurring minimal parameter overhead.
\end{abstract}

\begin{links}
    \link{Code}{https://github.com/iamwangyabin/RACE}
\end{links}

\section{Introduction}

Most existing AI-generated image detectors are trained offline on a fixed set
of generators and remain unchanged after deployment.
However, image-generation models continue to evolve, altering both the
distribution of generated images and their forgery cues.
As a result, detectors trained on previously available generators struggle
to remain effective over
time~\cite{wang2020cnn,ojha2023universal,epstein2023online}.
Collecting additional training data and retraining the entire model whenever a new generator
appears is expensive and too slow to respond to rapidly changing generated
content. A detector intended for long-term deployment therefore needs to learn
discriminative cues from emerging generators while retaining its ability
to distinguish real images from those produced by earlier generators.

\begin{figure}[t]
\centering
\includegraphics[width=0.98\columnwidth]{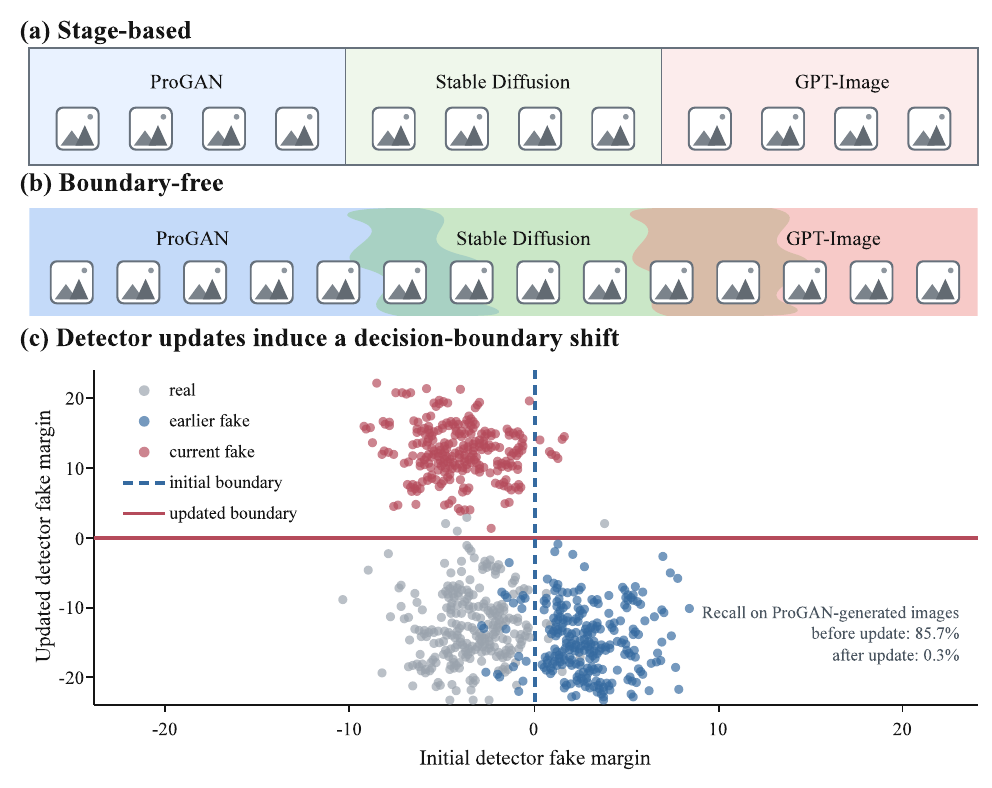}
\caption{Continual detection protocols and update-induced forgetting. (a)
Stage-based stream. (b) Boundary-free stream. (c) A detector update shifts the
decision boundary and reduces recall on ProGAN fake images from 85.7\% to 0.3\%.}
\label{fig:setting-comparison}
\end{figure}

Traditional continual learning often formulates incremental learning as a
sequence of tasks with clear boundaries, as shown in Figure~\ref{fig:setting-comparison}(a). Such boundaries rarely exist in
realistic deployments.
Boundary-free continual learning instead considers streams in which
task distributions may overlap, leaving no observable task
boundaries~\cite{bang2021rainbow,koh2022iblurry}.
In AI-generated image detection, the arrival of a new
generator does not imply that content produced by older generators disappears
at a particular moment. We accordingly study \emph{boundary-free online
continual AI-generated image detection}, where the learner receives only real/fake labels and processes a single-pass
stream that interleaves images from successive generators, as shown in Figure~\ref{fig:setting-comparison}(b).

Under this setting, a detector needs to tackle three key
challenges. First, it needs to decide \emph{when} to adapt as the stream changes.
Second, it needs to learn new forgery cues without forgetting previously learned
ones. Finally, it has to recognize images from both earlier and emerging
generators without knowing their generator identities. Most existing continual AI-generated image detectors
treat each generator as a separate task and rely on predefined stage
boundaries to determine when to adapt~\cite{li2023cddb,laiti2024prompt2guard,wang2026adaptive}.
This assumption is incompatible with boundary-free detection, where generator
identities are unavailable and transitions may be gradual. More
importantly, unlike semantic classes in conventional continual
classification, generator identities do not define naturally separable
categories in the forensic space, as different generators may exhibit
overlapping forgery cues.

A fundamental challenge lies in how to incorporate new
forgery cues into an existing detector. Directly updating the detector
with images from a new generator alters its decision boundary for all generators. As shown in
Figure~\ref{fig:setting-comparison}(c), such an update reduces recall on
ProGAN images from 85.7\% to 0.3\%. This observation suggests that knowledge
acquired from new generators should be selectively applied according to
the characteristics of each input image.

Inspired by the error-correction principle of boosting, we
preserve the knowledge acquired by the base detector and learn residual
corrections for \mbox{emerging forgery cues}. Extending this principle to a
boundary-free online data stream, however, raises two additional questions: when is a new
expert necessary, and which expert should be applied to an input?

To address the aforementioned problems, we propose
\method{} (\methodfull{}), which enables autonomous expert expansion and
input-specific expert selection within a shared forgery-discriminative
feature space. Specifically, we develop a Forgery-Discriminative Feature
Memory (FDFM) that selectively retains compact discriminative features from
multiple layers of a frozen ViT backbone. Based on these features, we
introduce Discrepancy-Guided Expert Expansion (DGEE) to identify persistent
shifts in class-conditional feature distributions and autonomously determine
when to create a new expert. Each newly created expert learns residual
corrections from incoming samples and class-balanced replay, while the base
detector and earlier experts remain frozen. However, as images from
different generators coexist in the stream, the most recently trained
expert may not be suitable for every input. We therefore introduce Feature
Signature Matching (FSM), which dynamically selects the most compatible
expert for each image by matching its features against the statistical
signatures of previously learned experts.

To systematically evaluate boundary-free continual detection, we further
construct \benchmark{}, a benchmark containing binary real/fake training and
held-out test images for up to 50 generators beyond ProGAN. Across four
\benchmark{}-$K$ protocols, \method{} improves Final AP over the strongest continual baseline by up
to 6.29 points with limited parameter overhead.
We make three contributions to online continual
AI-generated image detection.
\begin{itemize}
    \item We formalize boundary-free online continual detection of
    AI-generated images and establish \benchmark{} with 50 generators in the online stream.
    \item We introduce a residual correction approach to continual
    detection and propose \method{}, which preserves a frozen base detector
    and automatically creates and trains residual experts as the data
    distribution evolves.
    \item We develop a shared discriminative feature space that
    connects discrepancy-guided expansion, class-balanced residual learning,
    and per-image expert routing without access to generator identities.
\end{itemize}
\section{Related Work}

\subsection{AI-Generated Image Detection}

Early studies demonstrated that detectors trained on images
from one generator could generalize to unseen generators~\cite{wang2020cnn}.
This finding raises the question of which forensic cues transfer across
generators. One line of research seeks to identify common artifacts
introduced by image synthesis. For instance, upsampling operations can
leave characteristic dependencies between neighboring pixels~\cite{tan2024npr,zou2026e2genf},
while spectral analysis reveals inconsistencies in the frequency
domain~\cite{karageorgiou2025spai,wang2026sfah}. For diffusion-generated images,
reconstruction and inversion techniques further expose differences between
real and synthetic images~\cite{wang2023dire,ricker2024aeroblade,cazenavette2024fakeinversion}.
Another line of research explores the transferability of pretrained visual
representations. CLIP features and intermediate encoder representations
have shown promising generalization across diverse
generators~\cite{ojha2023universal,koutlis2024rine,cozzolino2024clip,wang2026qafd}.
OpenSDI combines CLIP and MAE features to detect and localize
diffusion-generated images in open-world settings~\cite{wang2025opensdi}.
PoundNet uses learnable prompts to adapt a vision-language model for
detection while preserving its ability to recognize objects~\cite{wang2026pennywise}.
CO-SPY brings these two lines of research together by combining semantic
features with pixel-level cues~\cite{cheng2025cospy}.

Despite their promising generalization performance, these
methods rely on the transferability of previously learned forgery cues to
unseen generators. As generation techniques evolve, some of these cues may
become increasingly unreliable. Moreover, detectors that remain fixed after
deployment cannot exploit newly available labeled data to correct their
systematic errors. These limitations highlight the need for continual
adaptation that preserves transferable knowledge while incorporating
emerging forgery cues.

\subsection{Continual AI-Generated Image Detection}

Continual learning studies how a model can adapt to a sequence of tasks or
domains while preserving knowledge learned from previous stages. Representative
strategies include regularization-based methods such as EWC~\cite{kirkpatrick2017ewc},
distillation-based methods~\cite{li2016lwf},
exemplar replay such as iCaRL~\cite{rebuffi2017icarl}, and episodic-memory or
retrieval methods such as GEM and MIR~\cite{lopezpaz2017gem,aljundi2019mir}.
Recent parameter-efficient continual learning methods further adapt pretrained
models through prompt learning~\cite{wang2022l2p,wang2022dualprompt,wang2022sprompt,
smith2023codaprompt}. Prompt generation and modulation further tailor prompts to individual
inputs~\cite{dai2025prompt,dai2026pgc}.
Other directions include low-rank or parameter-efficient
tuning~\cite{wei2025onlinelora,wu2025sdlora,wang2025hidepet}; random projections such as
RanPAC~\cite{mcdonnell2023ranpac}; and expert-based routing or mixture
designs \cite{aljundi2017expertgate,le2024mixture,cui2025cmoa,yan2026flyprompt,zhu2026iae}.
ESN combines stage-isolated classifiers by normalizing their energies
for aggregation~\cite{wang2023isolation}.
Streaming learning processes an ongoing data flow incrementally,
under limited storage and changing distributions~\cite{gomes2019streaming}.
Online continual learning additionally emphasizes retaining performance on
previously observed distributions. Here, the labels remain real/fake while
generators change. Adaptation uses the current batch and bounded
replay, and evaluation covers all seen generators.
Task-free and blurry online protocols further remove oracle task
identities, accommodate continuously changing or overlapping data distributions, and require
predictions to remain available throughout
learning~\cite{aljundi2019taskfree,koh2022iblurry}.

Recent studies apply this temporal view to AI-generated image
detection.
Earlier continual fake-media studies used distillation for
sequential domain adaptation~\cite{kim2021cored}, established heterogeneous
continual deepfake sequences~\cite{li2023cddb}, and learned domain-invariant
forgery clues with replay~\cite{pan2023dfil}.
E3 adapts a detector with generator-specific expert embedders~\cite{azizpour2024e3}.
More recent detector-update methods include exemplar-free conditioned
prompts~\cite{laiti2024prompt2guard}, content-agnostic
adapters~\cite{tang2025extensible}, lightweight model
merging~\cite{lu2025liteupdate}, and difficulty-aware replay
curricula~\cite{park2026curriculum}.
Expert or low-rank expert designs have also been explored for transferable
AI-generated image detection~\cite{liu2024mole}. SAIDO studies scene-aware
dynamic optimization for continual detection~\cite{hu2025saido}; the supplement
compares its setting with \benchmark{}.
Complementary benchmark efforts include AI-GenBench, in which detectors are
incrementally trained and evaluated on images from successive generators~\cite{pellegrini2025aigenbench}, and the CAID benchmark, which studies
continual binary detection and generator attribution under multiple replay
constraints~\cite{wang2025caidbenchmark}.

Despite this progress, existing methods are not specifically designed for the
boundary-free online stream studied here. Continual
AI-generated image detectors typically organize optimization around predefined
stage boundaries~\cite{li2023cddb,laiti2024prompt2guard,wang2026adaptive}, while
temporal benchmarks similarly partition data into externally specified
periods. Expert- and prompt-based methods learn modules from separated tasks or
domains~\cite{aljundi2017expertgate,wang2022sprompt}. Generic task-free
continual-learning methods remove explicit task identities, but either
consolidate changes into a shared adaptation path or detect and route generic
distribution regimes~\cite{wei2025onlinelora,ye2025demd,zhu2024tame}. ODDL also
uses a discrepancy criterion for dynamic expansion~\cite{ye2022oddl}. We study
how a detector can continually adapt to a changing mix of generators when
the classification task remains unchanged and generator identities are unavailable. \method{} processes a single-pass non-stationary stream,
detects persistent incompatibility in the observed forgery cues, and
creates a parameter-isolated residual expert around a frozen base detector.
It then retrieves a feature-compatible expert for each input without
generator identities or task boundaries.
\begin{figure*}[t]
\centering
\includegraphics[width=0.95\textwidth]{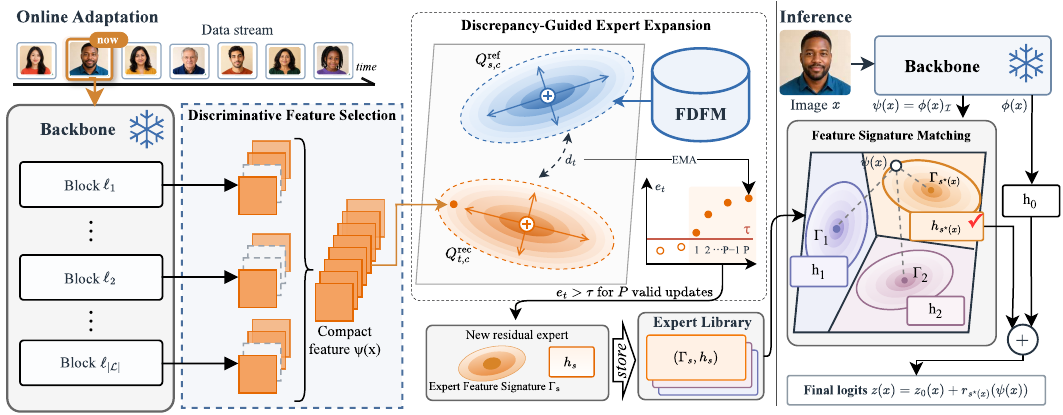}
\caption{Overview of \method{}. During online adaptation, the frozen backbone
produces compact forgery-discriminative features, which are written to FDFM.
DGEE compares the active class-conditional reference
$Q^{\mathrm{ref}}_{s,c}$ with the recent distribution
$Q^{\mathrm{rec}}_{t,c}$; a persistent discrepancy triggers a new residual expert $h_s$,
which is stored together with its expert feature signature $\Gamma_s$. At inference, FSM
selects $s^\star(x)$ by matching $\psi(x)$ to the stored expert feature signatures, and the
selected residual $r_{s^\star(x)}(\psi(x))$ is added to the always-active base
logits $z_0(x)$.}
\label{fig:race-method}
\end{figure*}
\section{\benchmark{} Benchmark}

\paragraph{Benchmark setting.}
To support the study of online continual detection, we establish
\benchmark{}, a boundary-free benchmark covering
ProGAN and up to 50 additional generators. Each \emph{source} consists of images
produced by a particular generator~\cite{wang2026dflip} and a corresponding set of real images.
We provide binary labels, source annotations, chronological
metadata, and source-specific training and held-out test splits.
Let
$y\in\{0,1\}$ denote the binary real/fake label. Formally, let
$\mathcal{G}=(g_0,\ldots,g_{J-1})$ denote the released chronological source
manifest, where $g_0$ is the ProGAN source used for detector initialization.
For each source $g_j$,
$\mathcal{D}^{\mathrm{tr}}_{g_j}$ and $\mathcal{D}^{\mathrm{te}}_{g_j}$ denote its original real/fake training and test splits, respectively. The online stream is constructed only
from the training splits, while the test splits are held out for evaluation.

After base training, the learner processes a single-pass stream of
mini-batches $\mathcal{B}_1,\mathcal{B}_2,\ldots$, containing only images and
binary real/fake labels. At each online update, the learner
can access only the current mini-batch and a bounded replay memory.
Generator identities, nominal bucket indices, and transition boundaries are
hidden from the learner, yielding a boundary-free setting.
To evaluate continual adaptation, we measure detection performance
on all previously seen sources at each checkpoint. The source
annotations and chronological manifest are retained only by the evaluator to
construct reproducible streams, determine when each source first appears, and
define source-wise test slices. This separation enables chronological
evaluation without exposing generator identities or task labels to the learner.

\paragraph{Protocols and overlapping transitions.}
We evaluate four \benchmark{}-$K$ protocols, $K\in\{10,20,30,50\}$, spanning increasing
stream lengths and source diversity. Here, $K$ counts post-base online sources.
The supplementary material provides the complete list of generators and
dataset statistics for each protocol.

To simulate gradual source transitions, we mix neighboring sources only in the
online stream while keeping the supervised ProGAN base data isolated.
We follow the blurry online continual-learning setting adopted by
FlyPrompt~\cite{moon2023siblurry,yan2026flyprompt}, adapting it to
streams ordered by generator release date in a fixed binary label space.
For each online source $g_j$, we partition its training data into a home subset
$\mathcal{H}_{g_j}$ that stays in its original bucket and two subsets assigned to adjacent nominal buckets:
\begin{align}
    \mathcal{D}^{\mathrm{tr}}_{g_j}
    &=
    \mathcal{H}_{g_j}
    \mathbin{\dot\cup}
    \mathcal{A}^{-}_{g_j}
    \mathbin{\dot\cup}
    \mathcal{A}^{+}_{g_j},
    \quad
    \frac{|\mathcal{A}^{-}_{g_j}|+|\mathcal{A}^{+}_{g_j}|}
         {|\mathcal{D}^{\mathrm{tr}}_{g_j}|}
    =\rho,
    \label{eq:overlap-partition}\\
    \widetilde{\mathcal{D}}_j
    &=
    \mathcal{H}_{g_j}
    \cup
    \mathcal{A}^{+}_{g_{j-1}}
    \cup
    \mathcal{A}^{-}_{g_{j+1}}.
    \label{eq:overlap-stage}
\end{align}
Here, $\widetilde{\mathcal{D}}_j$ denotes an evaluator-side nominal bucket, while the first and last online sources use their sole available online neighbor.
The default seeded construction protects the first $50\%$ of each source and
relocates $20\%$ of the remaining samples, yielding $\rho=0.1$. Each sample is
assigned to exactly one bucket and observed exactly once. During
online adaptation, boundary-free learners have no access to future samples
or information about stage boundaries.

\paragraph{Evaluation.}
Let $P_{t,g}^{m}$ denote performance under metric $m$ at evaluator checkpoint
$t$ on the held-out test slice of source $g$, and let $\mathcal{S}_t$ contain
the sources that have appeared in the observed stream prefix. We compute
the mean performance across all sources seen by checkpoint $t$ as
\begin{equation}
    A_t^m
    =
    \frac{1}{|\mathcal{S}_t|}
    \sum_{g\in\mathcal{S}_t}P_{t,g}^{m}.
\end{equation}
The two evaluation axes are then
\begin{align}
    \mathrm{Final}_T^m
    &=A_T^m,
    \label{eq:final-metric}\\
    \mathrm{Average}_T^m
    &=
    \frac{1}{T+1}
    \sum_{t=0}^{T}A_t^m.
    \label{eq:average-metric}
\end{align}
Final reports performance at the last checkpoint, whereas Average
summarizes performance across all checkpoints. Continual methods
report both axes, while once-for-all detectors are evaluated only at the final
checkpoint. Checkpoints occur after base training and at nominal bucket ends.
For boundary-free learners, these checkpoints neither alter the learner
state nor reveal when one stage ends and the next begins.
\section{Method}

\subsection{Overview of \method{}}

As shown in Figure~\ref{fig:race-method}, \method{} extracts
compact features from incoming images and stores them in FDFM. When DGEE
detects a persistent shift in the feature distribution, \method{} creates a
new residual expert. Using the current mini-batch and class-balanced replay
from FDFM, this expert learns to correct the frozen base detector's
predictions. At inference, FSM selects the expert whose signature best
matches the features of each test image.

Formally, let $f_\theta$ be an ImageNet-pretrained ViT
backbone~\cite{dosovitskiy2021vit}, $\phi(x)$
its multi-layer representation, and $z_0(x)=h_0(\phi(x))$ the logits of a
binary base head trained on the initial dataset $\mathcal{D}_0$
with the backbone frozen.
We denote the scaled output of residual
expert $h_s$ by $r_s(u)=\alpha_s h_s(u)$. We reserve index $0$ for the
frozen base head and index the residual experts by $s\in\{1,\ldots,S\}$.

\method{} retains the base logits and adds the correction produced by the
selected residual expert. For $S>0$, we compute the final logits
for an input image $x$ as
\begin{equation}
    z(x)=z_0(x)+r_{s^\star(x)}(\psi(x)),
    \label{eq:race-overall}
\end{equation}
where $\psi(x)$ is a compact forgery-discriminative feature and $s^\star(x)$ is
the index of the residual expert selected by feature compatibility. Before the first
residual expert is
created, the prediction reduces to $z_0(x)$.

\subsection{Forgery-Discriminative Feature Memory}

Forgery-Discriminative Feature Memory (FDFM) stores a compact
representation of each image for change detection and replay. We concatenate the class tokens from selected ViT blocks to
form $\phi(x)\in\mathbb{R}^{d}$. We use the weights of the frozen base
head to estimate the importance of each coordinate for distinguishing real
from fake images. To preserve information from different depths, we select
the same number of coordinates from each block. Let
$\mathcal{L}$ index these blocks and $\mathcal{J}_\ell$ denote the coordinates
of block $\ell$. If $W_0$ is the first linear projection of $h_0$, coordinate
$j$ receives the importance score $a_j=\lVert W_{0,\cdot j}\rVert_2^2$. For
each block $\ell$, we let
$\mathcal{I}_\ell$ contain the $k=d'/|\mathcal{L}|$ coordinates in
$\mathcal{J}_\ell$ with the largest scores. The retained indices and compact
feature are then
\begin{equation}
    \mathcal{I}=\bigcup_{\ell\in\mathcal{L}}\mathcal{I}_\ell,
    \qquad
    \psi(x)=\phi(x)_{\mathcal{I}}\in\mathbb{R}^{d'}.
    \label{eq:feature-importance}
\end{equation}
Selecting 384 coordinates from each of four blocks halves
the feature dimension from 3,072 to 1,536. We fix these indices after
base training. We normalize the compact feature vector $\psi(x)$ to
unit length before using it in DGEE and FSM.

FDFM maintains a fixed-size buffer of records
$m_i=(\psi(x_i),z_0(x_i),y_i)$ from the base data and the observed stream.
Each record contains the compact feature, the base logits,
and the binary label. The stored features and logits allow us to replay
earlier samples without retaining the original images or running the
backbone again.

\subsection{Discrepancy-Guided Expert Expansion}

At each online step, \method{} compares the recent feature distribution
with a fixed reference distribution to determine whether
a new expert is needed. We compare real and fake images
separately to reduce the effect of changes in class proportions.
Before the first expansion ($s=0$), we estimate the reference distributions
from the base training data. As new images arrive, we estimate the feature
distribution of each class using a sliding window of recent samples.
For each class $c\in\{0,1\}$, we model the reference and recent
distributions as diagonal Gaussians $Q^{\mathrm{ref}}_{s,c}$ and
$Q^{\mathrm{rec}}_{t,c}$, respectively.
To compare the two distributions symmetrically, we use
the dimension-normalized Jeffreys divergence~\cite{jeffreys1946invariant},
$D_{\mathrm{J}}(P,Q)=[D_{\mathrm{KL}}(P\|Q)+D_{\mathrm{KL}}(Q\|P)]/(2d')$.
Summing over both classes gives the discrepancy at step $t$,
\begin{equation}
    d_t
    =
    \sum_{c\in\{0,1\}}
    D_{\mathrm{J}}
    \left(Q^{\mathrm{ref}}_{s,c},Q^{\mathrm{rec}}_{t,c}\right).
    \label{eq:change-score}
\end{equation}
To reduce sensitivity to short-lived mini-batch fluctuations, we smooth this
score with an exponential moving average:
\begin{equation}
    e_t=\beta e_{t-1}+(1-\beta)d_t,
    \label{eq:change-ewma}
\end{equation}
where $\beta$ controls the smoothing rate. We calibrate the expansion
threshold $\tau$ using discrepancies between adjacent windows of base
training data. A valid update requires a minimum number of samples from
each class in both the reference set and the recent window.

When the smoothed discrepancy $e_t$ exceeds $\tau$ for $P$
consecutive valid updates, \method{} freezes the active expert, if any,
increments the expert index $s$, and creates a new residual expert
$h_s:\mathbb{R}^{d'}\rightarrow\mathbb{R}^{2}$. The feature distributions
estimated from the triggering window serve as the new references and
remain fixed until the next expansion.

We initialize the output layer of $h_s$ to zero and its learnable scale to $\alpha_s=0.2$, giving an initially zero
residual correction. To train the new expert, we compute
the mean cross-entropy separately for the current mini-batch $\mathcal{B}_t$
and a class-balanced replay batch $\mathcal{R}_t$ from FDFM. We minimize
the sum of these losses by updating only $h_s$ and $\alpha_s$. After each
update, we add the new records to FDFM and use only the features from
$\mathcal{B}_t$ to update the active expert's feature signature.

\subsection{Inference with Feature Signature Matching (FSM)}

As the expert library grows, \method{} must determine which
residual expert is most suitable for each test image without knowing
its generator identity. We expect an expert
to provide more accurate corrections for images that resemble those it
encountered while active.

To this end, we maintain a compact
\emph{feature signature} $\Gamma_s=(\mu_s,\sigma_s^2)$ for each
residual expert $h_s$. While $h_s$ is active, its DGEE reference
distributions remain fixed. We update the feature-wise mean and variance
in $\Gamma_s$ with each incoming batch. Since test labels are unknown,
we model both classes jointly with one diagonal Gaussian per expert.

Given a test image $x$, FSM evaluates the log-likelihood
of $\psi(x)$ under each expert's Gaussian model and selects the expert
with the highest score.
\begin{equation}
    s^\star(x)
    =
    \arg\max_{1\leq s\leq S}
    \log p\!\left(\psi(x)\mid\mu_s,\sigma_s^2\right).
    \label{eq:signature-matching}
\end{equation}
The selected expert provides a residual correction to the
frozen base detector's prediction, as defined in Eq.~\eqref{eq:race-overall}.
\section{Experiments}
\newcommand{\mpv}[2]{\ensuremath{#1_{\pm#2}}}
\newcommand{\bmpv}[2]{\ensuremath{\boldsymbol{#1_{\pm#2}}}}
\newcommand{\cmark}{\ensuremath{\checkmark}}

\begin{table*}[!t]
\centering
\small
\setlength{\tabcolsep}{1.75pt}
\begin{tabular*}{\textwidth}{@{\extracolsep{\fill}}ll*{8}{c}@{}}
\toprule
Method
& Venue
& \multicolumn{2}{c}{$K=10$}
& \multicolumn{2}{c}{$K=20$}
& \multicolumn{2}{c}{$K=30$}
& \multicolumn{2}{c}{$K=50$} \\
\cmidrule(lr){3-4}
\cmidrule(lr){5-6}
\cmidrule(lr){7-8}
\cmidrule(lr){9-10}
& & Final$\uparrow$ & Avg.$\uparrow$
& Final$\uparrow$ & Avg.$\uparrow$
& Final$\uparrow$ & Avg.$\uparrow$
& Final$\uparrow$ & Avg.$\uparrow$ \\
\midrule
CNNDetection
& CVPR'20
& \mpv{64.26}{0.12} & --
& \mpv{59.22}{0.25} & --
& \mpv{55.44}{0.37} & --
& \mpv{57.34}{0.37} & -- \\
UnivFD
& CVPR'23
& \mpv{70.26}{0.11} & --
& \mpv{75.30}{0.19} & --
& \mpv{65.25}{0.40} & --
& \mpv{62.01}{0.31} & -- \\
RINE
& ECCV'24
& \mpv{77.91}{0.40} & --
& \mpv{70.17}{0.36} & --
& \mpv{67.06}{0.33} & --
& \mpv{65.01}{0.20} & -- \\
PoundNet
& TPAMI'26
& \mpv{74.45}{0.05} & --
& \mpv{68.42}{0.10} & --
& \mpv{63.18}{0.12} & --
& \mpv{64.42}{0.23} & -- \\
\midrule
L2P\textdagger{}
& CVPR'22
& \mpv{68.70}{0.52} & \mpv{74.63}{0.22}
& \mpv{61.69}{0.83} & \mpv{71.21}{0.29}
& \mpv{62.49}{0.32} & \mpv{72.30}{0.73}
& \mpv{59.56}{0.32} & \mpv{62.89}{0.33} \\
DualPrompt\textdagger{}
& ECCV'22
& \mpv{65.92}{0.73} & \mpv{75.52}{0.83}
& \mpv{63.61}{0.58} & \mpv{70.97}{0.23}
& \mpv{65.08}{0.84} & \mpv{73.91}{0.37}
& \mpv{55.89}{0.93} & \mpv{63.64}{0.29} \\
S-Prompt\textdagger{}
& NeurIPS'22
& \mpv{71.26}{0.11} & \mpv{74.87}{0.33}
& \mpv{71.19}{0.05} & \mpv{75.24}{0.36}
& \mpv{65.56}{0.25} & \mpv{70.26}{0.18}
& \mpv{61.31}{0.30} & \mpv{63.24}{0.21} \\
CODA-Prompt\textdagger{}
& CVPR'23
& \mpv{70.90}{0.27} & \mpv{77.05}{0.27}
& \mpv{62.89}{0.29} & \mpv{73.38}{0.37}
& \mpv{65.70}{0.09} & \mpv{73.94}{0.26}
& \mpv{59.30}{0.10} & \mpv{64.72}{0.40} \\
RanPAC\textdagger{}
& NeurIPS'23
& \underline{\mpv{83.35}{0.39}} & \underline{\mpv{81.59}{0.23}}
& \underline{\mpv{80.61}{0.23}} & \underline{\mpv{82.65}{0.34}}
& \mpv{72.34}{0.14} & \underline{\mpv{77.55}{0.24}}
& \underline{\mpv{68.00}{0.06}} & \underline{\mpv{69.48}{0.28}} \\
Online-LoRA
& WACV'25
& \mpv{61.05}{0.28} & \mpv{64.23}{0.34}
& \mpv{55.09}{0.32} & \mpv{61.87}{0.10}
& \mpv{55.14}{0.30} & \mpv{58.99}{0.40}
& \mpv{52.08}{0.36} & \mpv{54.15}{0.12} \\
SD-LoRA\textdagger{}
& ICLR'25
& \mpv{72.13}{0.32} & \mpv{76.66}{0.37}
& \mpv{65.52}{0.36} & \mpv{72.88}{0.30}
& \mpv{71.25}{0.38} & \mpv{76.23}{0.21}
& \mpv{66.58}{0.31} & \mpv{67.71}{0.35} \\
NoRGa\textdagger{}
& NeurIPS'24
& \mpv{61.07}{0.37} & \mpv{67.26}{0.38}
& \mpv{61.79}{0.06} & \mpv{68.92}{0.19}
& \mpv{63.70}{0.13} & \mpv{67.89}{0.08}
& \mpv{58.07}{0.38} & \mpv{60.52}{0.11} \\
HiDe-Adapter\textdagger{}
& TPAMI'25
& \mpv{64.81}{0.32} & \mpv{76.65}{0.35}
& \mpv{63.99}{0.14} & \mpv{73.44}{0.35}
& \mpv{63.25}{0.19} & \mpv{71.91}{0.12}
& \mpv{60.15}{0.34} & \mpv{63.35}{0.35} \\
FlyPrompt\textdagger{}
& ICLR'26
& \mpv{76.45}{0.39} & \mpv{76.13}{0.21}
& \mpv{73.60}{0.40} & \mpv{76.62}{0.30}
& \underline{\mpv{72.68}{0.24}} & \mpv{77.27}{0.40}
& \mpv{67.92}{0.37} & \bmpv{69.78}{0.35} \\
\method{}
& Ours
& \bmpv{89.39}{0.08} & \bmpv{88.64}{0.01}
& \bmpv{81.12}{0.35} & \bmpv{82.72}{0.34}
& \bmpv{78.97}{0.26} & \bmpv{82.65}{0.17}
& \bmpv{70.58}{0.24} & \mpv{68.68}{0.11} \\
\bottomrule
\end{tabular*}
\normalsize
\caption{Results on the \benchmark{}-$K$ protocols in terms of average precision
(AP). All values are percentages. The best and second-best results are
highlighted in bold and underlined, respectively. Subscripts denote
standard deviations over three seeds.}
\label{tab:main-ap}
\end{table*}

\newcommand{\mainaccuracytable}{%
\begin{table*}[!t]
\centering
\small
\setlength{\tabcolsep}{1.75pt}
\begin{tabular*}{\textwidth}{@{\extracolsep{\fill}}ll*{8}{c}@{}}
\toprule
Method
& Venue
& \multicolumn{2}{c}{$K=10$}
& \multicolumn{2}{c}{$K=20$}
& \multicolumn{2}{c}{$K=30$}
& \multicolumn{2}{c}{$K=50$} \\
\cmidrule(lr){3-4}
\cmidrule(lr){5-6}
\cmidrule(lr){7-8}
\cmidrule(lr){9-10}
& & Final$\uparrow$ & Avg.$\uparrow$
& Final$\uparrow$ & Avg.$\uparrow$
& Final$\uparrow$ & Avg.$\uparrow$
& Final$\uparrow$ & Avg.$\uparrow$ \\
\midrule
CNNDetection
& CVPR'20
& \mpv{55.14}{0.17} & --
& \mpv{53.25}{0.22} & --
& \mpv{52.14}{0.23} & --
& \mpv{52.14}{0.11} & -- \\
UnivFD
& CVPR'23
& \mpv{57.14}{0.12} & --
& \mpv{64.26}{0.24} & --
& \mpv{61.12}{0.24} & --
& \mpv{61.77}{0.37} & -- \\
RINE
& ECCV'24
& \mpv{61.61}{0.16} & --
& \mpv{65.53}{0.15} & --
& \mpv{62.30}{0.07} & --
& \mpv{62.94}{0.18} & -- \\
PoundNet
& TPAMI'26
& \mpv{64.76}{0.37} & --
& \mpv{61.24}{0.37} & --
& \mpv{59.56}{0.14} & --
& \mpv{60.01}{0.16} & -- \\
\midrule
L2P\textdagger{}
& CVPR'22
& \mpv{65.95}{0.11} & \mpv{67.90}{0.34}
& \mpv{58.60}{0.10} & \mpv{64.90}{0.05}
& \mpv{59.10}{0.25} & \mpv{65.63}{0.30}
& \mpv{54.77}{0.16} & \mpv{58.20}{0.30} \\
DualPrompt\textdagger{}
& ECCV'22
& \mpv{61.66}{0.16} & \mpv{69.03}{0.27}
& \mpv{61.70}{0.16} & \mpv{64.79}{0.22}
& \mpv{58.71}{0.23} & \mpv{67.01}{0.09}
& \mpv{55.71}{0.26} & \mpv{59.34}{0.24} \\
S-Prompt\textdagger{}
& NeurIPS'22
& \mpv{65.45}{0.09} & \mpv{68.33}{0.21}
& \mpv{65.07}{0.21} & \mpv{69.28}{0.32}
& \mpv{60.98}{0.37} & \mpv{64.96}{0.19}
& \mpv{57.08}{0.15} & \mpv{59.90}{0.26} \\
CODA-Prompt\textdagger{}
& CVPR'23
& \mpv{67.73}{0.27} & \mpv{71.43}{0.19}
& \mpv{60.51}{0.30} & \mpv{67.19}{0.34}
& \mpv{60.84}{0.29} & \mpv{67.50}{0.15}
& \mpv{56.09}{0.34} & \mpv{60.04}{0.28} \\
RanPAC\textdagger{}
& NeurIPS'23
& \underline{\mpv{76.41}{0.25}} & \underline{\mpv{74.61}{0.12}}
& \bmpv{73.22}{0.17} & \underline{\mpv{74.91}{0.08}}
& \underline{\mpv{66.97}{0.25}} & \underline{\mpv{72.05}{0.35}}
& \underline{\mpv{64.29}{0.21}} & \underline{\mpv{64.94}{0.38}} \\
Online-LoRA
& WACV'25
& \mpv{60.58}{0.11} & \mpv{56.28}{0.22}
& \mpv{49.71}{0.31} & \mpv{57.13}{0.29}
& \mpv{50.78}{0.10} & \mpv{55.99}{0.16}
& \mpv{53.50}{0.22} & \mpv{51.95}{0.09} \\
SD-LoRA\textdagger{}
& ICLR'25
& \mpv{67.95}{0.10} & \mpv{69.89}{0.40}
& \mpv{62.26}{0.37} & \mpv{67.45}{0.31}
& \mpv{65.91}{0.09} & \mpv{68.25}{0.36}
& \mpv{61.55}{0.19} & \mpv{61.18}{0.18} \\
NoRGa\textdagger{}
& NeurIPS'24
& \mpv{57.57}{0.07} & \mpv{64.60}{0.12}
& \mpv{58.84}{0.24} & \mpv{64.04}{0.37}
& \mpv{60.19}{0.10} & \mpv{62.84}{0.39}
& \mpv{55.63}{0.06} & \mpv{57.44}{0.12} \\
HiDe-Adapter\textdagger{}
& TPAMI'25
& \mpv{62.48}{0.13} & \mpv{72.89}{0.26}
& \mpv{60.19}{0.33} & \mpv{68.83}{0.05}
& \mpv{58.64}{0.13} & \mpv{67.05}{0.06}
& \mpv{56.93}{0.05} & \mpv{59.02}{0.26} \\
FlyPrompt\textdagger{}
& ICLR'26
& \mpv{69.91}{0.28} & \mpv{69.93}{0.37}
& \mpv{66.01}{0.23} & \mpv{69.04}{0.37}
& \mpv{65.07}{0.29} & \mpv{70.43}{0.35}
& \mpv{62.43}{0.34} & \mpv{63.91}{0.18} \\
\method{}
& Ours
& \bmpv{80.04}{0.56} & \bmpv{80.23}{0.29}
& \underline{\mpv{72.27}{0.21}} & \bmpv{75.76}{0.19}
& \bmpv{69.90}{0.23} & \bmpv{74.72}{0.46}
& \bmpv{65.08}{0.05} & \bmpv{65.12}{0.13} \\
\bottomrule
\end{tabular*}
\normalsize
\caption{Results on the \benchmark{}-$K$ protocols in terms of accuracy. All values
are percentages. The best and second-best results are highlighted in bold and
underlined, respectively. Subscripts denote standard deviations over
three seeds.}
\label{tab:main-accuracy}
\end{table*}%
}

\subsection{Experimental Setup}

\paragraph{Evaluation protocol.}
For each \benchmark{} protocol, we compute AP and accuracy
on the held-out images of each source and average the results over all
sources seen so far. AP is our primary metric.
Accuracy uses a fixed threshold of $0.5$ for all methods.
We report Final and Average scores for continual learners.
Once-for-all detectors are evaluated only at the end of each stream.
The supplementary material also reports AUC and F1 for \method{}.

\paragraph{Baselines.}
To evaluate how well a fixed detector generalizes to
new generators, we train CNNDetection~\cite{wang2020cnn},
UnivFD~\cite{ojha2023universal}, RINE~\cite{koutlis2024rine}, and
PoundNet~\cite{wang2026pennywise} on ProGAN alone using
their official implementations.

Like \method{}, Online-LoRA~\cite{wei2025onlinelora}
adapts to the stream without stage information. The nine methods
marked with $\dagger$ receive explicit stage boundary information during
training. The
prompt-based baselines are
L2P~\cite{wang2022l2p}, DualPrompt~\cite{wang2022dualprompt},
S-Prompt~\cite{wang2022sprompt},
CODA-Prompt~\cite{smith2023codaprompt}, and
FlyPrompt~\cite{yan2026flyprompt}. The other four are
RanPAC~\cite{mcdonnell2023ranpac},
SD-LoRA~\cite{wu2025sdlora}, NoRGa~\cite{le2024mixture}, and the HiDe-Adapter
variant of HiDe-PET~\cite{wang2025hidepet}.

\paragraph{Implementation details.}
All continual methods start from the same
ImageNet-pretrained ViT-B/16
backbone~\cite{dosovitskiy2021vit} and process each incoming
mini-batch once. Unless otherwise specified, they use
AdamW~\cite{loshchilov2019adamw} with a learning rate of $10^{-3}$, a cosine
schedule, and a global batch size of $16$. Base training lasts $2$ epochs.
\method{} concatenates class-token features from
ViT blocks $\{3,6,9,12\}$. FDFM holds up to $8192$
records, each with a $1536$-dimensional feature vector.

We report the mean and standard deviation over three independent training
runs for each method in
Tables~\ref{tab:main-ap} and~\ref{tab:main-accuracy}.
The supplementary material provides implementation details for
\method{} and the continual learning baselines.

\subsection{Main Results}

\leavevmode Across all four \benchmark{} protocols, \method{} achieves
the highest Final AP and Average Accuracy without access
to stage boundaries (Tables~\ref{tab:main-ap} and~\ref{tab:main-accuracy}).
\method{} outperforms the strongest continual baseline by 6.04, 0.51, 6.29,
and 2.58 Final AP points on the 10-, 20-, 30-, and 50-stage streams, respectively.
Its strongest competitors, RanPAC and FlyPrompt, receive
explicit stage information, while \method{} determines when to expand its
expert library autonomously.
Compared with Online-LoRA, the only other boundary-free continual learner in
our evaluation, \method{} improves Final AP by 18.50--28.34 points.
The Final AP gain over the strongest detector trained
only on ProGAN exceeds five points on every stream. On \benchmark{}-10,
\method{} maintains its lead over RanPAC in Final AP when both methods
start from the same pretrained CLIP ViT-B model.

\method{} also achieves the best Average AP on the 10-, 20-, and 30-stage streams.
On \benchmark{}-50, it ranks third in Average AP (68.68)
behind FlyPrompt and RanPAC, but achieves the highest Final AP
(70.58) when evaluated across all 51 sources.
Despite the fivefold increase in online sources from
\benchmark{}-10 to \benchmark{}-50, the mean drop from peak to final AP
per source remains similar. The gap in Final AP is already apparent when
we average each source's AP at its first evaluation (see the supplementary material).

\mainaccuracytable

At a fixed threshold of $0.5$, \method{} leads RanPAC
in Average Accuracy by 5.62, 0.85, 2.67, and 0.18 points on the four
streams, respectively. On \benchmark{}-20, this advantage comes from
earlier stages, as \method{} trails RanPAC by 0.95 points at the final
evaluation. \method{} achieves the best Final Accuracy
on the 10-, 30-, and 50-stage streams, outperforming RanPAC, the
strongest continual baseline for this metric, by 3.63, 2.93, and 0.79 points, respectively.

\subsection{Ablation Studies}

Table~\ref{tab:component-ablation} evaluates the contributions and interactions
of residual experts, FDFM replay, DGEE, and FSM on \benchmark{}-10.
Each row reports a single run. Blank cells indicate disabled
components. The first row uses only the frozen detector.

\begin{table}[htbp]
\centering
\small
\setlength{\tabcolsep}{0pt}
\begin{tabular*}{\columnwidth}{@{\extracolsep{\fill}}ccccccc@{}}
\toprule
Expert
& Replay
& DGEE
& FSM
& Final AP$\uparrow$
& Average AP$\uparrow$
& Final Acc.$\uparrow$ \\
\midrule
{}     & {}     & {}     & {}     & 51.60 & 60.53 & 52.22 \\
\cmark & {}     & {}     & {}     & 62.41 & 68.76 & 59.38 \\
\cmark & \cmark & {}     & {}     & 76.92 & 80.41 & 70.26 \\
\cmark & \cmark & \cmark & {}     & 63.30 & 72.65 & 61.25 \\
\cmark & \cmark & {}     & \cmark & \underline{88.13} & \underline{87.00} & \underline{79.14} \\
\cmark & {}     & \cmark & \cmark & 81.10 & 80.58 & 71.23 \\
\midrule
\cmark & \cmark & \cmark & \cmark & \textbf{89.31} & \textbf{88.63} & \textbf{79.48} \\
\bottomrule
\end{tabular*}
\normalsize
\caption{Component ablation results on \benchmark{}-10.}
\label{tab:component-ablation}
\end{table}

\paragraph{Residual expert learning.}
A single wider expert with roughly as many parameters
as all 24 residual experts combined achieves 65.50 Final AP, compared with
89.31 for \method{}. This suggests that learning separate
corrections as the stream evolves is more effective than widening a single
expert. Updating the shared base head online also lowers Final AP (see the supplementary material).

\paragraph{Feature selection and replay.}
Selecting features within each ViT block halves feature
storage and improves Final AP by 4.57 points over retaining all coordinates. Disabling class-balanced replay lowers Final AP from 89.31 to
81.10 even when we retain the feature records used by DGEE and FSM.
With the same replay capacity, \method{} also \mbox{outperforms ER and MIR}.

\paragraph{Expert expansion and matching.}
On \benchmark{}-10, DGEE automatically creates 24 experts.
Without DGEE, we add experts at fixed intervals so that both settings have
the same number of experts at the end of the stream.
When we route every image to the latest expert, DGEE
trails fixed allocation in Final AP (63.30 vs.\ 76.92). With FSM, the
ranking reverses (89.31 vs.\ 88.13). The benefit of choosing when to add
experts thus depends on retrieving the appropriate expert for each image.
When all sources share the same pool of real images, FSM still yields
higher Final AP than routing every test image to the latest
expert.

With FSM, DGEE improves Final AP by 3.14 points over random
allocation with 24 experts and by 1.57 points over adding one expert per
stage. On the three longer streams, the mean Final AP of DGEE
also exceeds the reported scores for fixed allocation (see the supplementary material).

\paragraph{Robustness to stream variations.}
On \benchmark{}-10, \method{} outperforms RanPAC by 6.11
Final AP points at 50\% overlap, by 6.18 points when new generators appear at
irregular intervals,
and by 5.55 points when earlier sources reappear.
Increasing the overlap from 0\% to 50\% raises the number of experts
from 21 to 28 for the same set of generators. This suggests that DGEE
responds to how images from different generators mix in the stream.

\begin{table}[!b]
\centering
\small
\setlength{\tabcolsep}{1mm}
\begin{tabular*}{\columnwidth}{@{\extracolsep{\fill}}crrr@{}}
\toprule
$K$ & Experts & Expert params. (M) & Replay values (M) \\
\midrule
10 & 24  & 0.221 & 12.583 \\
20 & 45  & 0.415 & 12.583 \\
30 & 77  & 0.710 & 12.583 \\
50 & 110 & 1.015 & 12.583 \\
\bottomrule
\end{tabular*}
\normalsize
\caption{Residual-expert and replay growth of \method{}. Expert parameters exclude the frozen
backbone and base head. Replay reports the number of retained feature scalars
in the bounded 8,192-record buffer and is independent of numeric precision;
each record additionally stores two frozen base logits and one binary label.
M denotes millions.}
\label{tab:expert-growth}
\end{table}

\paragraph{Parameter efficiency.}
As the expert library grows from 24 to 110 experts,
its parameter count increases from $0.221$M to $1.015$M
(Table~\ref{tab:expert-growth}). Because only the active expert is trained,
each update optimizes at most 9,227 parameters. On \benchmark{}-10,
\method{} updates about 6.6\% as many parameters per mini-batch as L2P,
which updates the fewest parameters among the baselines (see \mbox{the supplementary material}).

Replay remains fixed at 8,192 records (12.583M feature values).
Expert storage grows with $S$. At inference, FSM scores
all $S$ signatures in $O(Sd')$ time and evaluates only the selected expert.
With 110 experts, median inference latency is 11.63~ms on an NVIDIA
RTX~3090.
\FloatBarrier
\section{Conclusion}

We introduce \benchmark{}, a benchmark that interleaves images from up to
50 generators to test whether detectors can learn new forgery cues while
retaining those learned earlier. \method{} trains a new residual expert
when it detects a persistent shift in image features, leaving the base
detector and earlier experts unchanged. By matching each image to an
expert's feature signature, \method{} can reuse earlier corrections
without knowing the generator identity. In our \benchmark{}-10 ablation,
this yields 89.31 Final AP, compared with 63.30 when every image is routed
to the latest expert. Across all four stream lengths, \method{} achieves
the highest Final AP and Average Accuracy without access to stage
boundaries.

In this work, we assume that real/fake labels are available as images
arrive. In practice, images from emerging generators may circulate long before
their authenticity is verified. An important direction for future work is to
extend \method{} to streams with delayed or limited supervision. Another
promising direction is to explore how existing experts can be reused or
consolidated to accommodate increasingly diverse generators with a limited
parameter budget.

\section*{Acknowledgments}
This work was supported by the National Natural Science Foundation of China
(Grant Nos.~62606119 and 62376070), the China Postdoctoral Science Foundation
(CPSF) under Grant No.~2026M794773, the Postdoctoral Fellowship Program of
CPSF under Grant No.~GZC20260895, and the Fundamental Research Funds for the
Central Universities (Grant Nos.~AUGA5710028726 and AUEA5740707726).

{\small
\FloatBarrier

}

\clearpage
\microtypesetup{activate=true}
\setcounter{equation}{0}
\setcounter{table}{0}
\setcounter{figure}{0}
\setcounter{algorithm}{0}
\setcounter{footnote}{0}
\renewcommand{\theequation}{S\arabic{equation}}
\renewcommand{\thetable}{S\arabic{table}}
\renewcommand{\thefigure}{S\arabic{figure}}
\renewcommand{\thealgorithm}{S\arabic{algorithm}}

\begingroup
\makeatletter
\let\c@aaai@eqfn\relax
\let\c@aaai@corrfn\relax
\let\theaaai@eqfn\relax
\let\theaaai@corrfn\relax
\let\titlearea\relax
\let\actualheight\relax
\makeatother
\title{\paperTitle\\[0.4em]{\large Supplementary Material}}
\author{\paperAuthors}
\maketitle
\endgroup
\pdfoutline goto page \thepage\space {/Fit} {Supplementary Material}

\section{\benchmark{} Benchmark}

\subsection{Comparison with Existing Benchmarks}

Table~\ref{tab:setting-comparison} compares the \benchmark{} benchmark
with related temporal and continual AI-generated image detection settings. The
four columns describe what the learner encounters during online adaptation.
In \benchmark{}, each \emph{source} groups the images produced by one generator
with a corresponding set of real images.
``Chronological'' means that generators appear in order of
release. ``Source overlap'' means that images from neighboring sources
can appear in the same stage. ``Bounded replay memory'' limits the number of
replay records a method can retain. ``Hidden boundaries'' means that
the learner receives no signal when the source changes or the evaluator
tests the model.

\begin{table}[!htbp]
\centering
\scriptsize
\setlength{\tabcolsep}{1.5pt}
\renewcommand{\arraystretch}{1.05}
\begin{tabular*}{\columnwidth}{@{\extracolsep{\fill}}p{0.44\columnwidth}cccc@{}}
\toprule
Setting
& \shortstack{Chrono-\\logical}
& \shortstack{Source\\overlap}
& \shortstack{Bounded\\replay memory}
& \shortstack{Hidden\\boundaries} \\
\midrule
Online Detection~\cite{supp-epstein2023online}
& Y & N & N & N \\
AI-GenBench~\cite{supp-pellegrini2025aigenbench}
& Y & N & N & N \\
E3~\cite{supp-azizpour2024e3}
& N & N & -- & N \\
\leavevmode AIGIDetectionBenchmark\newline\cite{supp-wang2026adaptive}
& Y & N & -- & N \\
SAIDO~\cite{supp-hu2025saido}
& N & N & Y & P \\
Ours
& Y & Y & Y & Y \\
\bottomrule
\end{tabular*}
\caption{Comparison of temporal and continual detection settings. Y denotes an
enforced property, N its absence, P partial satisfaction, and -- a property that
does not define the cited setting.}
\label{tab:setting-comparison}
\end{table}

Existing benchmarks typically evaluate detectors on a sequence
of clearly separated sources. In practice, images produced
by older generators remain prevalent as new models emerge.
\benchmark{} captures this evolving mixture of sources through four
nested protocols covering over 1.5 million images across 51 sources. By varying the stream length and degree of source overlap,
\benchmark{} enables systematic evaluation of how detectors adapt to
increasingly diverse generators under limited memory.
Furthermore, source-specific evaluation allows us to distinguish
insufficient adaptation to new generators from forgetting of
previously learned ones.

\subsection{Upstream Archives and Dataset Statistics}

The selected records originate from ForenSynths~\cite{supp-wang2020cnn},
GenImage~\cite{supp-zhu2023genimage}, ForgeryNet~\cite{supp-he2021forgerynet},
DF40~\cite{supp-yan2024df40}, DRCT-2M~\cite{supp-chen2024drct},
Dolos~\cite{supp-tantaru2024dolos}, DFBench~\cite{supp-wang2025dfbench},
OpenFake~\cite{supp-livernoche2025openfake}, and
DFLIP-3K~\cite{supp-wang2026dflip}.

The four \benchmark{} protocols use nested sets of sources
in the same chronological order. In \benchmark{}-$K$, $K$ counts the
sources introduced after base training on ProGAN. Including ProGAN,
\benchmark{}-10, -20, -30, and -50 cover 11, 21, 31, and 51 sources,
respectively. In Table~\ref{tab:protocol-scale}, Train/label and
Test/label give the number of training and test images per class.
Each split contains equal numbers of real and fake images.

\begin{table}[!htbp]
\centering
\scriptsize
\setlength{\tabcolsep}{5pt}
\begin{tabular*}{\columnwidth}{@{\extracolsep{\fill}}lrrr@{}}
\toprule
Protocol & Train/label & Test/label & All images \\
\midrule
\benchmark{}-10 & 430,059 & 11,000 & 882,118 \\
\benchmark{}-20 & 515,059 & 21,000 & 1,072,118 \\
\benchmark{}-30 & 585,059 & 31,000 & 1,232,118 \\
\benchmark{}-50 & 706,239 & 51,000 & 1,514,478 \\
\bottomrule
\end{tabular*}
\caption{Dataset size for each \benchmark{} protocol. ``All images'' includes all
real and fake images in the training and held-out test splits.}
\label{tab:protocol-scale}
\end{table}

Table~\ref{tab:stage50-manifest} reports the
complete list of generator model names and their upstream archives in release
order.

\begin{table}[!t]
\centering
\scriptsize
\setlength{\tabcolsep}{3pt}
\begin{tabular*}{\columnwidth}{@{\extracolsep{\fill}}p{0.38\columnwidth}p{0.58\columnwidth}@{}}
\hline
Generator name & Upstream archive(s) \\
\hline
ProGAN & ForenSynths \\
DeepFakes & ForgeryNet \\
BigGAN & GenImage + ForenSynths \\
Pluralistic & Dolos \\
MaskGAN & ForgeryNet \\
FSGAN & ForgeryNet \\
StyleGAN2 & DF40 + ForgeryNet \\
StarGAN2 & ForgeryNet \\
FaceShifter & ForgeryNet \\
ATVG-Net & ForgeryNet \\
FOMM & ForgeryNet \\
DiscoFaceGAN & ForgeryNet \\
DDIM & DF40 \\
VQGAN & DF40 \\
MMreplacement & ForgeryNet \\
SBS & ForgeryNet \\
BlendFace & ForgeryNet \\
ADM & GenImage \\
StyleGAN3 & DF40 \\
LaMa & Dolos \\
VQDM & GenImage \\
GLIDE & GenImage \\
LDM & DRCT-2M \\
RePaint-P2 & Dolos \\
StyleGANXL & DF40 \\
Wukong & GenImage \\
SD1.5 & GenImage + DFLIP-3K \\
SD2.1 & OpenFake + DFLIP-3K \\
DiT & DF40 \\
Midjourney v5 & GenImage \\
SDXL-base & OpenFake + DFLIP-3K \\
SD1.5 DreamShaper & OpenFake + DFLIP-3K \\
RDDM & DF40 \\
PixArt-alpha & DF40 \\
Kandinsky-3 & DFBench \\
Playground & DFBench \\
Pony & OpenFake \\
SiT & DF40 \\
PixArt-sigma & DFBench \\
LaVi-Bridge & DFBench \\
FLUX.1 & OpenFake + DFLIP-3K \\
Illustrious & DFLIP-3K \\
Janus & DFBench \\
SD3.5 & OpenFake + DFLIP-3K \\
infinity & DFBench \\
GPT-Image-1 & OpenFake + DFLIP-3K \\
Imagen-4 & OpenFake + DFLIP-3K \\
Qwen-Image & OpenFake + DFLIP-3K \\
Chroma & OpenFake + DFLIP-3K \\
Z-Image & DFLIP-3K \\
Qwen-Image 2 & DFLIP-3K \\
\hline
\end{tabular*}
\caption{All generator model names and upstream archives used by
\benchmark{}-50, listed in release order.}
\label{tab:stage50-manifest}
\end{table}

\begingroup
\paragraph{Data release.}
We will release the \benchmark{} sample lists and protocol files on Hugging Face.
Each record includes its binary label, source identifier, upstream archive,
and train/test assignment. Images will be redistributed in accordance with
their original licenses and access conditions.

The upstream license statements include CC BY-NC-SA 4.0 for
GenImage\footnote{\raggedright\url{https://github.com/GenImage-Dataset/GenImage/blob/main/License}}
and Dolos,\footnote{\url{https://github.com/bit-ml/dolos\#license}}
CC BY-NC 4.0 for DF40\footnote{\url{https://github.com/YZY-stack/DF40\#license}}
and OpenFake,\footnote{\url{https://huggingface.co/datasets/ComplexDataLab/OpenFake}}
and Apache-2.0 in the DFBench dataset
card.\footnote{\url{https://huggingface.co/datasets/IntMeGroup/DFBench}}
GenImage also specifies additional dataset terms.
\par\endgroup

\subsection{Stream Construction}

Within each source and split, the protocol samples equal numbers of real and
fake images. We mix training images from adjacent sources to create
overlap between stages. Test images remain grouped by source for
evaluation, so we can track performance on each source as the stream
progresses.

The \benchmark{} annotation index contains source and
nominal-stage metadata for evaluation. The online learner receives only
\texttt{images}, binary \texttt{labels}, and its method state. Generator names,
raw task IDs, nominal stage IDs, and evaluator checkpoint IDs are reserved for
the evaluator. A separate test slice for each source is used for stage-wise
measurement and does not affect expert allocation.

The \benchmark{} stream builder uses a deterministic two-level permutation.
Here, $r_{\mathrm{seed}}$ is the run seed, $j$ is the position of a source in
the nominal chronology, $p_{\mathrm{prot}}$ is the percentage forced to remain
in that source's home bucket, and $p_{\mathrm{reloc}}$ is the percentage of the
remaining eligible samples moved to an adjacent bucket. Within each source, the
builder first permutes indices with seed
$r_{\mathrm{seed}}+1{,}000{,}003+j$. It then relocates the fraction
$(1-p_{\mathrm{prot}}/100)(p_{\mathrm{reloc}}/100)$ exactly once. Records that
remain and records received from neighboring sources are permuted separately
within the real and fake subsets with seed $r_{\mathrm{seed}}+j$, then
interleaved round-robin to avoid long same-label runs. The ProGAN base bucket
is excluded from this transformation.

Under the default protocol, we train the base detector on
ProGAN and split each online batch of 16 images evenly across workers.
The overlap
rate $\rho$ is the fraction of each source's training samples relocated to
adjacent stream buckets.
We keep 50\% of each nominal-source bucket in place and
relocate 20\% of the remaining eligible samples to adjacent buckets, giving an
effective adjacent relocation rate of $\rho=0.1$. The evaluator checkpoints the
model at the end of each nominal stage. Each learner update contains only images
and binary labels (real $=0$, fake $=1$), without source or boundary
metadata.

\subsection{Evaluation Protocol and Metrics}

Each \benchmark{}-$K$ protocol starts with ProGAN and introduces
$K\in\{10,20,30,50\}$ additional sources in chronological order.
Within each protocol, all methods use the same images
and follow the same source order. We evaluate
the continual detectors after base training and at the end of each stage.
At each checkpoint $t$, we test the current detector on held-out images from
every source seen so far. If $P_{t,g}^{m}$ is the
score for source $g$ under metric $m$ and $\mathcal{S}_t$ is the set of sources
seen by that checkpoint, the seen-source score is
\begin{equation}
    A_t^m=\frac{1}{|\mathcal{S}_t|}
    \sum_{g\in\mathcal{S}_t}P_{t,g}^{m}.
    \label{eq:supp-seen-source}
\end{equation}
The Final score is $A_T^m$ at the last checkpoint. The Average
score is the mean of $A_t^m$ over all $T+1$ checkpoints, including the
one after base training.

Average precision (AP) and area under the receiver operating characteristic
curve (AUC) assess score ranking without fixing a decision threshold.
We compute accuracy and F1 at a fixed real/fake threshold of $0.5$.
F1 is the harmonic mean of precision and recall. AP
forgetting is the average drop from each source's best checkpoint AP to its
final AP. AP plasticity is the average AP obtained when a source is first
evaluated after its online update. Higher values are preferred for all reported
metrics except forgetting.

\section{Implementation Details}

\subsection{Image Preprocessing}

All images are decoded in RGB. During training,
each image is resized to $224\times224$, randomly cropped to $224\times224$
with four pixels of padding, randomly flipped horizontally, and transformed by
the ImageNet AutoAugment policy. The tensor is scaled to $[0,1]$ and normalized
by the ImageNet mean
$(0.485,0.456,0.406)$ and standard deviation
$(0.229,0.224,0.225)$. Evaluation is deterministic: RGB decoding,
$224\times224$ resizing, conversion to a tensor, and the same normalization.
The same decoding and preprocessing pipeline is applied to the ProGAN
initialization and all online sources.

\begingroup
\subsection{Implementation of \method{}}

\paragraph{Base training and initialization.}
We freeze the ImageNet-pretrained ViT-B/16~\cite{supp-dosovitskiy2021vit} and
train the base head on ProGAN for two epochs. The head applies layer
normalization to the 3,072-dimensional feature, followed by a bias-free
linear projection to 16 dimensions and a linear classifier with two outputs.

We minimize cross-entropy with AdamW~\cite{supp-loshchilov2019adamw} using an
initial learning rate of $10^{-3}$, weight decay of $10^{-4}$, and a cosine
learning rate schedule. After training, we freeze the head and retain the 384
highest-scoring coordinates from each of blocks 3, 6, 9, and 12. These
1,536 coordinates remain fixed throughout the stream.

\paragraph{Calibrating the expansion threshold.}
To measure how much features vary within a single source, we use up to
20,000 ProGAN training images. We shuffle real and fake images separately,
interleave them, and divide the sequence into nonoverlapping windows of
512 images. We compute the discrepancy between each pair of adjacent
windows and set $\tau$ to the 95th percentile of the scores ($\eta=0.05$).
We estimate the initial real and fake reference distributions from
ProGAN features stored in the Forgery-Discriminative Feature Memory
(FDFM). We set all hyperparameters before online training using
only training data.

\paragraph{Online expert training.}
Algorithm~\ref{alg:race} summarizes online training with mini-batches of
16 images. For change detection and Feature Signature Matching (FSM),
we normalize each compact feature vector to unit length.

Discrepancy-Guided Expert Expansion (DGEE) tracks the latest 512 images.
We compute a discrepancy only when the window and reference set each
contain at least 16 real and 16 fake images. We smooth valid scores with
an exponential moving average ($\beta=0.9$).

Once the window is full, we add an expert if the smoothed score exceeds
$\tau$ for three consecutive valid updates ($P=3$). We fit the new
reference distributions to this window. We then clear the window, reset
the moving average and counter, and wait 1,024 images before restarting
the count.

Each expert follows the design of the base head, with a
1,536-dimensional input and a four-dimensional bottleneck. We set the
output weights and bias to zero and the scale to $\alpha_s=0.2$. The
feature signature $\Gamma_s$ tracks each feature's mean and variance
while $h_s$ is active. FSM considers only experts whose
signatures are based on at least two samples. When computing the
log-likelihood, we use a minimum variance of $10^{-4}$ for each feature.

After initialization, we pair the current mini-batch $\mathcal{B}_t$ with
a class-balanced replay sample $\mathcal{R}_t$ of 128 records from FDFM.
FDFM replay uses equal real/fake quotas whenever records with both
labels are available.
We compute the mean cross-entropy for each batch and add the two losses.
We optimize only $h_s$ and $\alpha_s$ with AdamW (learning rate $10^{-3}$,
weight decay $10^{-4}$). Replay uses the stored features and base logits.
We update $\Gamma_s$ with the current features. From the first batch
onward, FDFM stores the compact features, base logits, and labels of
the most recent 8,192 images.

\begin{algorithm}[!tbp]
\caption{Online updates in \method{}.}
\label{alg:race}
\begin{algorithmic}[1]
\STATE Calibrate $\tau$ using ProGAN training windows.
\STATE Fit the class references to ProGAN features in FDFM.
\STATE Set $s\gets 0$ (no active expert).
\FOR{each incoming mini-batch $\mathcal{B}_t$}
    \STATE Extract the compact features and update DGEE.
    \IF{DGEE detects a change}
        \STATE Freeze the previous expert, if any.
        \STATE Set $s\gets s+1$ and create $(h_s,\alpha_s)$.
        \STATE Fit the new references on the triggering window.
    \ENDIF
    \IF{$s>0$}
        \STATE Select replay records $\mathcal{R}_t$ from FDFM.
        \STATE Optimize $h_s$ and $\alpha_s$ on $\mathcal{B}_t$ and $\mathcal{R}_t$.
        \STATE Initialize or update $\Gamma_s$ with the current features.
    \ENDIF
    \STATE Append the current records to FDFM.
\ENDFOR
\end{algorithmic}
\end{algorithm}
\par\endgroup

\subsection{Continual Learning Baselines}

\leavevmode All ten baselines start from the same ImageNet-pretrained ViT-B/16
as \method{}. We adapt each classifier to distinguish real from fake images.

For the nine baselines marked with $\dagger$ in the main paper,
each \benchmark{} stage serves as one training task. We indicate when each
stage ends without revealing generator identities. \method{} and
Online-LoRA receive no such signal. At test time, we provide only the image.
Methods that select among several prompts or adapters base their choice
on the image features.

\textbf{L2P} and \textbf{DualPrompt} select prompts by matching
image features to learned prompt keys. L2P selects the five best matches
from a pool of 30 prompts, each five tokens long. At each stage boundary,
it advances its task counter. DualPrompt uses a shared five-token prompt in
the first two ViT blocks. In the next three blocks, it learns a new set of
20-token expert prompts for each stage.

\textbf{CODA-Prompt} learns at least one new 20-token prompt
component per stage in the first five blocks. For each image, it uses attention
to combine the components learned so far.

\textbf{S-Prompt} and \textbf{FlyPrompt} each learn one 20-token
prompt per stage in the first five blocks. S-Prompt summarizes each stage
with five feature prototypes. For a test image, it finds the closest prototype
in feature space and uses the prompt from that stage. FlyPrompt updates a
router at the end of each stage. The router uses a random projection of the
image features to select a prompt.

\textbf{NoRGa} learns a new five-token prefix for each stage, while
\textbf{HiDe-Adapter} learns a new adapter with a 20-dimensional bottleneck.
Both methods apply these modules in the first five blocks and align their
classifiers at the end of each stage. At test time, a learned router uses a
random projection of the image features to select the prefix or adapter.

\textbf{Online-LoRA} and \textbf{SD-LoRA} adapt the query and value
projections in every attention block. Online-LoRA uses rank 4 and a learning
rate of $2\times10^{-4}$. It retains the 64 images with the highest loss and
consolidates successive updates into one model for inference. SD-LoRA trains
a new rank-10 branch ($\alpha=0.8$) for each stage and combines the branches
learned so far into a single adapter at test time.

\textbf{RanPAC} uses 64-dimensional adapters and a random
projection to obtain 10,000-dimensional image features. At the end of each
stage, it updates two matrices ($Q$ and $G$) that summarize the features
and labels seen so far. It uses these matrices to compute a single binary
classifier in closed form.
\section{Additional Experimental Results}
\label{sec:additional-controls}

\subsection{Adaptation and Retention}

To assess retention, we
compare each source's peak AP with its AP at the end of the stream
(Table~\ref{tab:race-detailed-metrics}). The average drop is 4.33 points
on \benchmark{}-10 and 4.19 points on \benchmark{}-50, even though the
latter includes five times as many online sources. Across the four
protocols, AP forgetting ranges from 3.28 to 5.26 points.

The gap in detection performance between the shortest and
longest streams is already evident when \method{} first encounters
a source. At the first evaluation of each source, \method{} averages
92.88 AP on \benchmark{}-10 and 73.31 AP on \benchmark{}-50.
This 19.57-point gap in AP plasticity is close to the 18.81-point gap
in Final AP.

\begin{table}[!htbp]
\centering
\scriptsize
\setlength{\tabcolsep}{2pt}
\begin{tabular*}{\columnwidth}{@{\extracolsep{\fill}}lcccc@{}}
\toprule
Metric & 10-stage & 20-stage & 30-stage & 50-stage \\
\midrule
Final AP$\uparrow$ & \suppmpv{89.39}{0.08} & \suppmpv{81.12}{0.35} & \suppmpv{78.97}{0.26} & \suppmpv{70.58}{0.24} \\
Average AP$\uparrow$ & \suppmpv{88.64}{0.01} & \suppmpv{82.72}{0.34} & \suppmpv{82.65}{0.17} & \suppmpv{68.68}{0.11} \\
Final AUC$\uparrow$ & \suppmpv{88.03}{0.24} & \suppmpv{80.42}{0.18} & \suppmpv{78.28}{0.32} & \suppmpv{70.27}{0.11} \\
Final Accuracy$\uparrow$ & \suppmpv{80.04}{0.56} & \suppmpv{72.27}{0.21} & \suppmpv{69.90}{0.23} & \suppmpv{65.08}{0.05} \\
Average Accuracy$\uparrow$ & \suppmpv{80.23}{0.29} & \suppmpv{75.76}{0.19} & \suppmpv{74.72}{0.46} & \suppmpv{65.12}{0.13} \\
Final F1$\uparrow$ & \suppmpv{80.39}{0.34} & \suppmpv{71.18}{0.25} & \suppmpv{70.38}{0.41} & \suppmpv{64.79}{0.01} \\
AP forgetting$\downarrow$ & \suppmpv{4.33}{0.06} & \suppmpv{5.26}{0.42} & \suppmpv{3.28}{0.21} & \suppmpv{4.19}{0.25} \\
AP plasticity$\uparrow$ & \suppmpv{92.88}{0.01} & \suppmpv{85.48}{0.01} & \suppmpv{80.59}{0.52} & \suppmpv{73.31}{0.22} \\
\bottomrule
\end{tabular*}
\caption{Mean performance of \method{} over three training seeds.
Subscripts give the standard deviation. AP forgetting is
measured in points and the other metrics in percent.}
\label{tab:race-detailed-metrics}
\end{table}

\begingroup
\subsection{Robustness to Stream Variations}

By default, we move 10\% of each source's training images to adjacent
stages. On \benchmark{}-10, we vary the overlap between sources, the
intervals between source arrivals, and whether earlier sources reappear
(Table~\ref{tab:extended-streams}). \method{} outperforms RanPAC in all five
settings. Its Final AP advantage is 6.11 points at 50\% overlap, 6.18
points when sources arrive at irregular intervals, and 5.55 points when
earlier sources reappear. With the same ten online sources, DGEE creates
24 experts at $\rho=0.1$ and 28 at $\rho=0.5$.

\begin{table}[!htbp]
\centering
\scriptsize
\setlength{\tabcolsep}{3pt}
\begin{tabular*}{\columnwidth}{@{\extracolsep{\fill}}lrrr@{}}
\toprule
Stream variant & \method{} & RanPAC & Gain \\
\midrule
No overlap ($\rho=0$) & 82.47 & 74.63 & +7.84 \\
30\% overlap ($\rho=0.3$) & 83.84 & 74.62 & +9.22 \\
50\% overlap ($\rho=0.5$) & 80.69 & 74.58 & +6.11 \\
Irregular arrivals & 80.76 & 74.58 & +6.18 \\
Source recurrence & 80.15 & 74.60 & +5.55 \\
\bottomrule
\end{tabular*}
\caption{Final AP (\%) on five variants of \benchmark{}-10. Gains are in
AP points relative to RanPAC. The first two \method{} values also appear
in Table~\ref{tab:additional-race-ablation}.}
\label{tab:extended-streams}
\end{table}

We compare the default 10\% overlap
with 0\% and 30\% overlap (Table~\ref{tab:additional-race-ablation}).
DGEE creates 21, 24, and 27 experts at overlap rates of
0\%, 10\%, and 30\%, respectively. Final AP is highest at the default
10\% overlap.

\subsection{Comparisons with Equal Replay Capacity}

With a replay capacity of 8,192 records on \benchmark{}-10, ER and MIR
achieve 80.08 and 78.53 Final AP, respectively, compared with 89.39 for
\method{} (Tables~\ref{tab:main-ap} and~\ref{tab:replay-clip-controls}).

\subsection{Results with CLIP Initialization}

With a shared CLIP ViT-B initialization,
\method{} achieves 96.16 Final AP, outperforming RanPAC by 4.85 points
(Table~\ref{tab:replay-clip-controls}). This result shows that the advantage
of \method{} extends to a different pretrained representation.

\begin{table}[!htbp]
\centering
\scriptsize
\setlength{\tabcolsep}{4pt}
\begin{tabular*}{\columnwidth}{@{\extracolsep{\fill}}llr@{}}
\toprule
Control & Method & Final AP (\%) \\
\midrule
8,192-record FDFM & ER & 80.08 \\
& MIR & 78.53 \\
& \method{} & 89.39 \\
\midrule
Shared CLIP ViT-B & RanPAC & 91.31 \\
& \method{} & 96.16 \\
\bottomrule
\end{tabular*}
\caption{Final AP on \benchmark{}-10 with equal replay capacity (top)
and a shared CLIP ViT-B initialization (bottom).}
\label{tab:replay-clip-controls}
\end{table}
\par\endgroup
\section{Ablation Studies}

\subsection{Component Analysis}

All ablations use the same \benchmark{}-10 reference configuration and change
only the factor named by a row unless stated otherwise. The reference retains
at most 8,192 FDFM records in first-in, first-out (FIFO) order, replays 128
records per update with equal real/fake quotas when both real and fake records
are available, uses rank-4 residual experts, and routes with the
mean-and-variance likelihood in Eq.~\eqref{eq:signature-matching} of the main paper. The ``Experts'' column gives the number of
residual experts at the end of the stream.

Table~\ref{tab:core-component-ablation} examines the contributions of three components. ``No
residual expert'' leaves the frozen base detector unchanged. ``No FDFM replay''
retains DGEE and trains the active expert on the current
mini-batch alone. ``Latest-expert routing'' keeps the same trained expert bank but
sends every test image to the most recently created expert instead of using
FSM.

\begin{table}[!htbp]
\centering
\scriptsize
\setlength{\tabcolsep}{2pt}
\begin{tabular*}{\columnwidth}{@{\extracolsep{\fill}}lcccc@{}}
\toprule
Core variant & Final AP$\uparrow$ & Average AP$\uparrow$ & Final Acc.$\uparrow$ & Experts \\
\midrule
Full \method{} & 89.31 & 88.63 & 79.48 & 24 \\
No residual expert & 51.60 & 60.53 & 52.22 & 0 \\
No FDFM replay & 81.10 & 80.58 & 71.23 & 24 \\
Latest-expert routing & 63.30 & 72.65 & 61.25 & 24 \\
\bottomrule
\end{tabular*}
\caption{Core-component ablation on \benchmark{}-10.}
\label{tab:core-component-ablation}
\end{table}

The frozen detector achieves 51.60 Final AP. Training residual
experts on the current mini-batches alone raises Final AP to 81.10.
Replaying stored features adds 8.21 points, bringing Final AP to 89.31.
With the same 24 trained experts, routing every image to the latest
expert reduces Final AP to 63.30. The 26.01-point advantage of FSM
shows the benefit of choosing an expert for each image.

\subsection{Expert Expansion}

\paragraph{Expansion strategies.}
Table~\ref{tab:allocation-ablation} examines how the number of
experts and the timing of their creation affect detection. We compare
two single-expert models with bottleneck widths of 4 and 142.
The wider expert has approximately the same number of parameters as
all 24 experts in \method{} combined.

To study when to add experts, we compare DGEE with two
schedules that match its final count of 24 experts on \benchmark{}-10.
The fixed schedule adds experts at regular intervals based on the known
stream length. The random schedule adds them at randomly selected points.
A third strategy, the boundary oracle, adds one expert at each stage
boundary supplied by the evaluator.

\begin{table}[!htbp]
\centering
\scriptsize
\setlength{\tabcolsep}{2pt}
\begin{tabular*}{\columnwidth}{@{\extracolsep{\fill}}lcccc@{}}
\toprule
Expansion & Final AP$\uparrow$ & Average AP$\uparrow$ & Final Acc.$\uparrow$ & Experts \\
\midrule
DGEE (full \method{}) & \textbf{89.31} & \textbf{88.63} & 79.48 & 24 \\
Single shared residual expert & 65.49 & 74.27 & 62.45 & 1 \\
Parameter-matched residual expert & 65.50 & 73.73 & 62.70 & 1 \\
Fixed-interval allocation & 88.13 & 87.00 & 79.14 & 24 \\
Random allocation & 86.17 & 85.19 & 77.68 & 24 \\
Oracle nominal boundary & 87.74 & 87.31 & \textbf{79.52} & 10 \\
\bottomrule
\end{tabular*}
\caption{Ablation of expert allocation. The fixed and random
schedules match the final number of experts created by DGEE.}
\label{tab:allocation-ablation}
\end{table}

Increasing the bottleneck width of a single expert from 4 to 142 raises
Final AP from 65.49 to 65.50. With a similar parameter budget, \method{}
achieves 89.31 Final AP by training separate experts at different points
in the stream. The timing of expansion also matters. With 24 experts,
the fixed and random schedules achieve 88.13 and 86.17 Final AP,
respectively. The boundary oracle creates 10 experts and achieves
87.74 Final AP.

\paragraph{Effect of stream length.}
Both allocation strategies in Table~\ref{tab:dgee-extended} use FSM.
DGEE decides when to add experts online. Fixed allocation spaces them
evenly over the known stream length.
At $K=10,20,30,50$, the three-seed means in Table~\ref{tab:main-ap} exceed
the separately reported fixed-allocation scores by 1.09, 4.60, 8.79, and
4.32 AP points, respectively.

\begin{table}[!htbp]
\centering
\scriptsize
\setlength{\tabcolsep}{3pt}
\begin{tabular*}{\columnwidth}{@{\extracolsep{\fill}}lrrr@{}}
\toprule
Comparison & DGEE + FSM & Fixed + FSM & Gap \\
\midrule
$K=10$ & $89.39\pm0.08$ & $88.30\pm0.42$ & +1.09 \\
$K=20$ & $81.12\pm0.35$ & 76.52 & +4.60 \\
$K=30$ & $78.97\pm0.26$ & 70.18 & +8.79 \\
$K=50$ & $70.58\pm0.24$ & 66.26 & +4.32 \\
\bottomrule
\end{tabular*}
\caption{Final AP (\%) with FSM. We compare
DGEE results from Table~\ref{tab:main-ap} with fixed-allocation
experiments. Values with $\pm$ show the mean and standard deviation over
three seeds. Gaps are in AP points.}
\label{tab:dgee-extended}
\end{table}

\begin{table}[!htbp]
\centering
\scriptsize
\setlength{\tabcolsep}{3pt}
\begin{tabular*}{\columnwidth}{@{\extracolsep{\fill}}lccc@{}}
\toprule
DGEE variant & Final AP$\uparrow$ & Average AP$\uparrow$ & Experts \\
\midrule
Full DGEE & \textbf{89.31} & \textbf{88.63} & 24 \\
Label-agnostic statistics & 85.14 & 84.25 & 21 \\
No EWMA & 84.87 & 85.01 & 29 \\
Persistence $P=1$ & 85.19 & 85.05 & 25 \\
No cooldown & 73.69 & 76.17 & 50 \\
Fixed threshold $\tau$ & 51.60 & 60.53 & 0 \\
Persistence $P=5$ & 85.71 & 85.75 & 25 \\
Half-size detector window & 80.97 & 82.57 & 31 \\
Double-size detector window & 86.85 & 85.57 & 36 \\
False-alarm level $\eta=0.01$ & 85.12 & 84.93 & 21 \\
False-alarm level $\eta=0.10$ & 84.66 & 84.60 & 33 \\
No recent-memory initialization & 85.05 & 84.83 & 24 \\
\bottomrule
\end{tabular*}
\caption{Component and sensitivity analysis of DGEE. The expert cap is the
maximum number of residual experts a run may create.}
\label{tab:detector-ablation}
\end{table}

\begin{table*}[t]
\centering
\scriptsize
\setlength{\tabcolsep}{3pt}
\begin{tabular*}{\textwidth}{@{\extracolsep{\fill}}llccccc@{}}
\toprule
Variant & Selection & Stored dim. & Values (M) & Relative & Final AP$\uparrow$ & Average AP$\uparrow$ \\
\midrule
Uncompressed FDFM & All & $3072$ & $25.166$ & $1.00\times$ & 84.74 & 85.56 \\
\method{}-384 & Top 96/block & $384$ & $3.146$ & $0.125\times$ & 76.25 & 78.96 \\
\method{}-768 & Top 192/block & $768$ & $6.291$ & $0.25\times$ & 81.34 & 82.82 \\
Random-1536 & Random & $1536$ & $12.583$ & $0.50\times$ & 81.03 & 82.29 \\
GlobalTopK-1536 & Top globally & $1536$ & $12.583$ & $0.50\times$ & 85.17 & 85.28 \\
\method{}-1536 & Top 384/block & $1536$ & $12.583$ & $0.50\times$ & \textbf{89.31} & \textbf{88.63} \\
\bottomrule
\end{tabular*}
\caption{Ablation of FDFM storage and forgery-discriminative feature
selection. ``Top'' coordinates are ranked by their frozen base-head importance;
``/block'' enforces an equal quota across the four selected ViT blocks.}
\label{tab:storage-selection}
\end{table*}

\paragraph{Hyperparameter sensitivity.}
Table~\ref{tab:detector-ablation} examines how the expansion
rule affects detection performance and the number of experts. DGEE compares separate real and fake
diagonal-Gaussian summaries of the recent and reference FDFM features. Their
symmetric divergence gives the raw discrepancy $d_t$. The exponentially
weighted moving average (EWMA) in Eq.~\eqref{eq:change-ewma} of the main paper turns the
sequence of raw values into $e_t$; with $\beta=0.9$, the previous smoothed state
has 90\% weight and the new discrepancy has 10\% weight. A trigger requires
$e_t>\tau$ for $P=3$ consecutive valid updates. The threshold $\tau$ is calibrated
from base-stage windows at false-alarm level $\eta=0.05$, while the warm-up and
cooldown control when this test is allowed to run.

We vary one aspect of the expansion rule at a time. ``Label-agnostic statistics'' fits
one distribution over all samples instead of separate real/fake distributions.
``No EWMA'' sets
$\beta=0$, so the trigger uses only $d_t$. The $P=1$ and $P=5$ rows require one
and five consecutive exceedances, respectively. ``No cooldown'' permits another
trigger immediately after allocation, while ``fixed threshold'' replaces
base-stage calibration with $\tau=2$. Lowering $\eta$ raises the threshold by selecting a higher
percentile of the calibration scores. The ``No recent-memory
initialization'' variant omits the step that fits the new DGEE reference
distributions to the window that triggered expansion.

Table~\ref{tab:detector-ablation} shows that the effectiveness of
expert expansion depends on when new experts are created and how DGEE
initializes its reference distributions. With nearly identical numbers of experts (24--25), requiring
three consecutive updates above the threshold ($P=3$) improves Final AP by
4.12 and 3.60 points over $P=1$ and $P=5$, respectively. This suggests that
a short period of observation helps distinguish persistent distribution
shifts from transient fluctuations while allowing timely adaptation to new
generators.

Estimating the new DGEE reference distributions from recent
features improves Final AP by 4.26 points. Both variants create 24 experts.
The cooldown period allows each new expert to learn from subsequent batches before
another expansion occurs. The cooldown raises Final AP by 15.62 points
while reducing the expert count from 50 to~24.

\subsection{Feature Selection and Replay}

\paragraph{Feature selection.}
We examine how feature selection affects detection performance and
the storage required by FDFM (Table~\ref{tab:storage-selection}). All variants start with the same 3,072
coordinates obtained by concatenating the 768-dimensional class
tokens from four ViT blocks. For
coordinate $j$, the selection score is the squared $\ell_2$ norm of the
corresponding column in the frozen base head's first projection; a larger score
means that the base detector assigns more weight to that coordinate. The
uncompressed row keeps all coordinates. The three \method{} rows keep an equal
number of the highest-scoring coordinates from each block: 96, 192, or 384 per
block for total dimensions of 384, 768, or 1,536. Random-1536 tests the same
storage budget without importance selection, while GlobalTopK-1536 takes the
1,536 highest scores across all four blocks without reserving equal space for
each block. The retained features are used by DGEE, replay, and FSM, so each row
changes the representation shared by all three operations.

``Stored dim.'' is the number of retained feature coordinates in one memory
record. ``Values (M)'' multiplies that dimension by the fixed capacity of 8,192
records and reports the resulting feature scalars in millions. ``Relative''
divides this count by the uncompressed 3,072-dimensional count; it does not
include the two frozen base logits and one binary label also stored in each
record.

Selecting 384 coordinates from each of the four ViT blocks
halves feature storage and raises Final AP from 84.74 to 89.31, a gain
of 4.57 points over storing all 3,072 coordinates. With the same budget
of 1,536 coordinates, selecting features within each block outperforms
global top-$K$ selection by 4.14 points and random selection by 8.28
points. Reducing the budget further to 768 or 384 coordinates lowers
Final AP. The selected representation stores
$8{,}192\times1{,}536=12.583$M feature values, plus two base logits and one label
per record, and this FDFM cost stays fixed as the stream grows.

\paragraph{Replay.}
We vary one factor at a time on \benchmark{}-10
(Table~\ref{tab:additional-race-ablation}). We compare
class-balanced sampling with uniform sampling from FDFM. We also test
three alternatives to FIFO retention. We clear FDFM whenever DGEE
creates an expert, retain only records associated with the active expert,
or use reservoir sampling to give all previously seen records an equal
chance of remaining in memory.

We compare the default FDFM capacity of 8,192 records with two
smaller capacities (2,048 and 4,096 records) and a longer retention
window (16,384 records). In a separate experiment, we double the replay
batch size from 128 to 256 records per update.

\begin{table}[!t]
\centering
\scriptsize
\setlength{\tabcolsep}{2pt}
\begin{tabular*}{\columnwidth}{@{\extracolsep{\fill}}lcccc@{}}
\toprule
Variant & Final AP$\uparrow$ & Average AP$\uparrow$ & Final Acc.$\uparrow$ & Experts \\
\midrule
Full \method{} & \textbf{89.31} & \textbf{88.63} & 79.48 & 24 \\
\addlinespace[2pt]
\multicolumn{5}{@{}l}{\itshape Replay and memory} \\
Uniform FDFM sampling & 85.00 & 84.77 & 75.73 & 24 \\
Reset FDFM on change & 85.67 & 85.42 & 75.90 & 24 \\
Active-expert-only FDFM & 85.58 & 85.37 & 75.90 & 24 \\
Reservoir FDFM & 83.44 & 83.90 & 75.40 & 24 \\
FDFM capacity 2,048 & 85.68 & 85.22 & 76.07 & 24 \\
FDFM capacity 4,096 & 85.43 & 85.04 & 75.72 & 24 \\
FDFM window 16,384 & 84.55 & 84.43 & 75.96 & 24 \\
FDFM batch 256 & 85.09 & 84.81 & 75.89 & 24 \\
\addlinespace[2pt]
\multicolumn{5}{@{}l}{\itshape Expert routing} \\
Nearest-mean matching & 83.34 & 84.27 & 74.59 & 24 \\
Max-fake-score matching & 60.28 & 67.38 & 50.07 & 24 \\
Max-confidence matching & 65.63 & 74.77 & 63.57 & 24 \\
\addlinespace[2pt]
\multicolumn{5}{@{}l}{\itshape Residual update} \\
Rank-1 expert & 82.01 & 83.10 & 73.31 & 24 \\
Rank-16 expert & 86.30 & 85.79 & 77.02 & 24 \\
Online base-head unfreezing & 62.72 & 72.68 & 56.31 & 24 \\
Fixed $\alpha=0.2$ & 84.21 & 84.32 & 75.05 & 24 \\
\addlinespace[2pt]
\multicolumn{5}{@{}l}{\itshape Stream overlap} \\
Stream overlap $\rho=0$ & 82.47 & 86.51 & 75.52 & 21 \\
Stream overlap $\rho=0.3$ & 83.84 & 84.77 & 76.67 & 27 \\
\bottomrule
\end{tabular*}
\caption{One-factor ablations on \benchmark{}-10. The first row is the full
\method{} reference; every later row changes only the named replay, routing,
residual, or overlap setting.}
\label{tab:additional-race-ablation}
\end{table}

We examine how sampling and retention affect replay. The
default strategy balances real and fake samples in each replay batch
and retains the most recent 8,192 records. Changing the sampling rule,
retention policy, buffer size, or replay batch size lowers Final AP by
3.63--5.87 points across the variants in Table~\ref{tab:additional-race-ablation}.

\subsection{Expert Selection}

\paragraph{Routing strategies.}
\leavevmode We compare FSM with three routing rules. Nearest-mean matching
selects the expert whose signature mean is closest to the test feature,
ignoring variance. The other two rules select the expert with the highest
fake score or the most confident binary prediction.

FSM uses both the mean and variance of each expert's features
and outperforms nearest-mean matching by 5.97 Final AP points (Table~\ref{tab:additional-race-ablation}).
Selecting the expert with the highest fake score or the most confident
prediction reduces Final AP by 29.03 and 23.68 points, respectively.
These results suggest that feature similarity is a better guide to expert
selection than prediction confidence.

\paragraph{Shared real images.}
To test whether differences in real images across sources help FSM
select experts, we use the same pool of real images for all sources
on \benchmark{}-10. With this shared pool, FSM outperforms latest-expert
routing by 18.91 Final AP points, compared with 26.01 points under the
default protocol (Table~\ref{tab:routing-diagnostics}).

An offline oracle with access to the true labels achieves over 99.99 AP
in both settings. Under the default protocol, at least one other expert
correctly classifies 97.67\% of the images misclassified under FSM.
This proportion is 95.65\% when all sources share the same pool of
real images.

On the default \benchmark{}-10 stream, FSM routes 78.67\% of fake images
and 51.35\% of real images to experts created while the corresponding
source was present in the training stream.

\begin{table}[!htbp]
\centering
\scriptsize
\setlength{\tabcolsep}{3pt}
\begin{tabular*}{\columnwidth}{@{\extracolsep{\fill}}lrr@{}}
\toprule
Diagnostic & Default & Shared pool \\
\midrule
FSM gain over latest expert (AP points) & +26.01 & +18.91 \\
True-label oracle AP (\%) & $>99.99$ & $>99.99$ \\
FSM errors correctable by another expert (\%) & 97.67 & 95.65 \\
\bottomrule
\end{tabular*}
\caption{Expert selection on \benchmark{}-10. An error is correctable if
at least one other expert predicts the true label. We report the percentage
of such errors among all errors made with FSM.}
\label{tab:routing-diagnostics}
\end{table}

\subsection{Residual Expert Training}

\leavevmode With expert allocation fixed, we compare the default rank-4
bottleneck with rank-1 and rank-16 alternatives. We also test the effects
of updating the base head online and fixing the residual scale at
$\alpha=0.2$ in separate experiments (Table~\ref{tab:additional-race-ablation}).

Rank-4 experts achieve higher Final AP than either rank-1
or rank-16 experts. Learning the residual scale $\alpha$ also improves
Final AP over fixing it at 0.2. Among the changes to the residual update,
training the base head leads to the largest drop in Final AP, from 89.31
to 62.72. These results favor adapting the residual expert while keeping
the shared detector frozen.

\section{Efficiency Analysis}

\subsection{Parameter Efficiency}

The expert library grows from 24 experts on \benchmark{}-10
to 110 on \benchmark{}-50 (Table~\ref{tab:expert-growth} in the main
paper). Only the active expert and its scale are trainable online.
Each online update optimizes at most 9,227 parameters.

Among the ten baselines in Table~\ref{tab:parameter-efficiency},
L2P updates the fewest parameters per mini-batch (about 140,000).
\method{} updates at most 6.6\% as many.

\begin{table}[!htbp]
\centering
\scriptsize
\renewcommand{\arraystretch}{1.0}
\setlength{\tabcolsep}{2pt}
\begin{tabular*}{\columnwidth}{@{\extracolsep{\fill}}lrrr@{}}
\toprule
Method & Total (M) & Extra (M) & Updated (M) \\
\midrule
L2P & 85.938 & 0.138 & 0.140 \\
Online-LoRA & 86.095 & 0.295 & 0.149 \\
RanPAC & 86.316 & 0.516 & 0.516 \\
DualPrompt & 86.323 & 0.523 & 0.525 \\
S-Prompt & 86.645 & 0.845 & 0.846 \\
CODA-Prompt & 86.729 & 0.929 & 0.931 \\
FlyPrompt & 86.789 & 0.989 & 0.846 \\
NoRGa & 86.926 & 1.126 & 1.016 \\
HiDe-Adapter & 88.237 & 2.437 & 2.327 \\
SD-LoRA & 89.855 & 4.055 & 0.370 \\
\midrule
\method{} & 86.077 & 0.277 & \textbf{0.009} \\
\bottomrule
\end{tabular*}
\caption{Model parameters in millions on \benchmark{}-10.
Total and Extra give the final model size with and without the shared
backbone, respectively. Updated gives the number of parameters optimized
per mini-batch.}
\label{tab:parameter-efficiency}
\end{table}

Each expert has 3,072 LayerNorm parameters, 6,144 weights in
a bias-free projection from 1,536 to four dimensions, ten parameters in
the binary output layer, and one learnable scale. The 24 experts on
\benchmark{}-10 contain 221,448 parameters in total. Together with the
frozen base head, they add 0.277M parameters to the ImageNet-pretrained
ViT-B/16~\cite{supp-dosovitskiy2021vit}.
At $K=50$, the 110 residual experts contain 1.015M parameters.

In a separate
comparison with matched parameter counts (Table~\ref{tab:allocation-ablation}),
a single expert achieves 65.50 Final AP, compared with 89.31 for \method{}.

\subsection{Memory Consumption}

Table~\ref{tab:parameter-efficiency} counts model parameters only.
We track the memory used by FSM, DGEE, and replay separately. Each expert's
feature signature stores one sample count and two statistics per
feature coordinate (a mean and a second moment), for a total of 3,073
scalars. Table~\ref{tab:storage-selection} reports the storage for
replay features.
Storage for experts and their signatures
grows with the number of experts $S$.

FDFM stores up to 8,192 records. Each contains a 1,536-dimensional
feature vector, two base logits, and a label. At full capacity, the
FP32 feature vectors occupy 48 MiB, and the entire buffer occupies
48.13 MiB. For comparison, RanPAC's $10{,}000\times10{,}000$ matrix
$G$ alone occupies 381.47 MiB in FP32.

\subsection{Inference Cost}

At inference,
\method{} runs the backbone once, scores all stored signatures, and
evaluates the selected expert.
Scoring all signatures takes
$O(Sd')$ time.
With 110 residual experts, \method{} achieves a median inference latency
of 11.63 ms on an NVIDIA RTX 3090.

\FloatBarrier


\begin{thebibliography}{62}
\providecommand{\natexlab}[1]{#1}

\bibitem[{Aljundi et~al.(2019)Aljundi, Belilovsky, Tuytelaars, Charlin, Caccia,
  Lin, and Page-Caccia}]{aljundi2019mir}
Aljundi, R.; Belilovsky, E.; Tuytelaars, T.; Charlin, L.; Caccia, M.; Lin, M.;
  and Page-Caccia, L. 2019.
\newblock Online Continual Learning with Maximally Interfered Retrieval.
\newblock In \emph{Advances in Neural Information Processing Systems}.

\bibitem[{Aljundi, Chakravarty, and Tuytelaars(2017)}]{aljundi2017expertgate}
Aljundi, R.; Chakravarty, P.; and Tuytelaars, T. 2017.
\newblock Expert Gate: Lifelong Learning with a Network of Experts.
\newblock In \emph{CVPR}.

\bibitem[{Aljundi, Kelchtermans, and Tuytelaars(2019)}]{aljundi2019taskfree}
Aljundi, R.; Kelchtermans, K.; and Tuytelaars, T. 2019.
\newblock Task-Free Continual Learning.
\newblock In \emph{CVPR}, 11254--11263.

\bibitem[{Azizpour et~al.(2024)Azizpour, Nguyen, Shrestha, Xu, Kim, and
  Stamm}]{azizpour2024e3}
Azizpour, A.; Nguyen, T.~D.; Shrestha, M.; Xu, K.; Kim, E.; and Stamm, M.~C.
  2024.
\newblock {E3}: Ensemble of Expert Embedders for Adapting Synthetic Image
  Detectors to New Generators Using Limited Data.
\newblock In \emph{CVPR Workshops}, 4334--4344.

\bibitem[{Bang et~al.(2021)Bang, Kim, Yoo, Ha, and Choi}]{bang2021rainbow}
Bang, J.; Kim, H.; Yoo, Y.; Ha, J.-W.; and Choi, J. 2021.
\newblock Rainbow Memory: Continual Learning with a Memory of Diverse Samples.
\newblock In \emph{CVPR}, 8218--8227.

\bibitem[{Cazenavette et~al.(2024)Cazenavette, Sud, Leung, and
  Usman}]{cazenavette2024fakeinversion}
Cazenavette, G.; Sud, A.; Leung, T.; and Usman, B. 2024.
\newblock {FakeInversion}: Learning to Detect Images from Unseen Text-to-Image
  Models by Inverting Stable Diffusion.
\newblock In \emph{CVPR}, 10759--10769.

\bibitem[{Cheng et~al.(2025)Cheng, Lyu, Wang, Zhang, and
  Sehwag}]{cheng2025cospy}
Cheng, S.; Lyu, L.; Wang, Z.; Zhang, X.; and Sehwag, V. 2025.
\newblock {CO-SPY}: Combining Semantic and Pixel Features to Detect Synthetic
  Images by {AI}.
\newblock In \emph{CVPR}, 13455--13465.

\bibitem[{Cozzolino et~al.(2024)Cozzolino, Poggi, Corvi, Niessner, and
  Verdoliva}]{cozzolino2024clip}
Cozzolino, D.; Poggi, G.; Corvi, R.; Niessner, M.; and Verdoliva, L. 2024.
\newblock Raising the Bar of AI-Generated Image Detection with CLIP.
\newblock In \emph{CVPR Workshops}.

\bibitem[{Cui et~al.(2025)Cui, Zhao, Yu, Cai, Wang, Jin, Kot, Liu, and
  Li}]{cui2025cmoa}
Cui, Y.; Zhao, J.; Yu, Z.; Cai, R.; Wang, X.; Jin, L.; Kot, A.~C.; Liu, L.; and
  Li, X. 2025.
\newblock {CMoA}: Contrastive Mixture of Adapters for Generalized Few-Shot
  Continual Learning.
\newblock \emph{IEEE Transactions on Multimedia}, 27: 5533--5547.

\bibitem[{Dai et~al.(2025)Dai, Hong, Wang, Ma, Jiang, and Wang}]{dai2025prompt}
Dai, Y.; Hong, X.; Wang, Y.; Ma, Z.; Jiang, D.; and Wang, Y. 2025.
\newblock Prompt Customization for Continual Learning.
\newblock \emph{IEEE Transactions on Artificial Intelligence}, 6(5):
  1373--1385.

\bibitem[{Dai et~al.(2026)Dai, Hong, Wang, Ma, Yang, Jiang, and
  Wang}]{dai2026pgc}
Dai, Y.; Hong, X.; Wang, Y.; Ma, Z.; Yang, J.; Jiang, D.; and Wang, Y. 2026.
\newblock Dual-Attention based prompt generation and catalyzing for
  instance-wise continual learning.
\newblock \emph{Pattern Recognition}, 172: 112685.

\bibitem[{Dosovitskiy et~al.(2021)Dosovitskiy, Beyer, Kolesnikov, Weissenborn,
  Zhai, Unterthiner, Dehghani, Minderer, Heigold, Gelly, Uszkoreit, and
  Houlsby}]{dosovitskiy2021vit}
Dosovitskiy, A.; Beyer, L.; Kolesnikov, A.; Weissenborn, D.; Zhai, X.;
  Unterthiner, T.; Dehghani, M.; Minderer, M.; Heigold, G.; Gelly, S.;
  Uszkoreit, J.; and Houlsby, N. 2021.
\newblock An Image Is Worth 16x16 Words: Transformers for Image Recognition at
  Scale.
\newblock In \emph{International Conference on Learning Representations}.

\bibitem[{Epstein et~al.(2023)Epstein, Jain, Wang, and
  Zhang}]{epstein2023online}
Epstein, D.~C.; Jain, I.; Wang, O.; and Zhang, R. 2023.
\newblock Online Detection of AI-Generated Images.
\newblock In \emph{Proceedings of the IEEE/CVF International Conference on
  Computer Vision Workshops}.

\bibitem[{Gomes et~al.(2019)Gomes, Read, Bifet, Barddal, and
  Gama}]{gomes2019streaming}
Gomes, H.~M.; Read, J.; Bifet, A.; Barddal, J.~P.; and Gama, J.~a. 2019.
\newblock Machine Learning for Streaming Data: State of the Art, Challenges,
  and Opportunities.
\newblock \emph{ACM SIGKDD Explorations Newsletter}, 21(2): 6--22.

\bibitem[{Hu et~al.(2026)Hu, Cheng, Zhang, Xie, and Yin}]{hu2025saido}
Hu, Y.; Cheng, Y.; Zhang, Y.; Xie, Y.; and Yin, Z. 2026.
\newblock SAIDO: Generalizable Detection of AI-Generated Images via Scene-Aware
  and Importance-Guided Dynamic Optimization in Continual Learning.
\newblock In \emph{CVPR}, 3876--3886.

\bibitem[{Jeffreys(1946)}]{jeffreys1946invariant}
Jeffreys, H. 1946.
\newblock An Invariant Form for the Prior Probability in Estimation Problems.
\newblock \emph{Proceedings of the Royal Society of London. Series A.
  Mathematical and Physical Sciences}, 186(1007): 453--461.

\bibitem[{Karageorgiou et~al.(2025)Karageorgiou, Papadopoulos, Kompatsiaris,
  and Gavves}]{karageorgiou2025spai}
Karageorgiou, D.; Papadopoulos, S.; Kompatsiaris, I.; and Gavves, E. 2025.
\newblock Any-Resolution AI-Generated Image Detection by Spectral Learning.
\newblock In \emph{CVPR}, 18706--18717.

\bibitem[{Kim, Tariq, and Woo(2021)}]{kim2021cored}
Kim, M.; Tariq, S.; and Woo, S.~S. 2021.
\newblock {CoReD}: Generalizing Fake Media Detection with Continual
  Representation Using Distillation.
\newblock In \emph{Proceedings of the 29th ACM International Conference on
  Multimedia}, 337--346.

\bibitem[{Kirkpatrick et~al.(2017)Kirkpatrick, Pascanu, Rabinowitz, Veness,
  Desjardins, Rusu, Milan, Quan, Ramalho, Grabska-Barwinska, Hassabis, Clopath,
  Kumaran, and Hadsell}]{kirkpatrick2017ewc}
Kirkpatrick, J.; Pascanu, R.; Rabinowitz, N.; Veness, J.; Desjardins, G.; Rusu,
  A.~A.; Milan, K.; Quan, J.; Ramalho, T.; Grabska-Barwinska, A.; Hassabis, D.;
  Clopath, C.; Kumaran, D.; and Hadsell, R. 2017.
\newblock Overcoming Catastrophic Forgetting in Neural Networks.
\newblock \emph{Proceedings of the National Academy of Sciences}, 114(13):
  3521--3526.

\bibitem[{Koh et~al.(2022)Koh, Kim, Ha, and Choi}]{koh2022iblurry}
Koh, H.; Kim, D.; Ha, J.-W.; and Choi, J. 2022.
\newblock Online Continual Learning on Class Incremental Blurry Task
  Configuration with Anytime Inference.
\newblock In \emph{International Conference on Learning Representations}.

\bibitem[{Koutlis and Papadopoulos(2024)}]{koutlis2024rine}
Koutlis, C.; and Papadopoulos, S. 2024.
\newblock Leveraging Representations from Intermediate Encoder-Blocks for
  Synthetic Image Detection.
\newblock In \emph{European Conference on Computer Vision}, 394--411.

\bibitem[{Laiti et~al.(2024)Laiti, Liberatori, De~Min, and
  Ricci}]{laiti2024prompt2guard}
Laiti, F.; Liberatori, B.; De~Min, T.; and Ricci, E. 2024.
\newblock Conditioned Prompt-Optimization for Continual Deepfake Detection.
\newblock In \emph{Pattern Recognition}, volume 15309 of \emph{Lecture Notes in
  Computer Science}, 64--79.

\bibitem[{Le et~al.(2024)Le, Nguyen, Nguyen, Nguyen, Pham, Ngo, and
  Ho}]{le2024mixture}
Le, M.; Nguyen, A.; Nguyen, H.; Nguyen, T.; Pham, T.; Ngo, L.~V.; and Ho, N.
  2024.
\newblock Mixture of Experts Meets Prompt-Based Continual Learning.
\newblock In Globerson, A.; Mackey, L.; Belgrave, D.; Fan, A.; Paquet, U.;
  Tomczak, J.; and Zhang, C., eds., \emph{Advances in Neural Information
  Processing Systems}, volume~37. Curran Associates, Inc.

\bibitem[{Li et~al.(2023)Li, Huang, Paudel, Wang, Shahbazi, Hong, and
  Van~Gool}]{li2023cddb}
Li, C.; Huang, Z.; Paudel, D.~P.; Wang, Y.; Shahbazi, M.; Hong, X.; and
  Van~Gool, L. 2023.
\newblock A Continual Deepfake Detection Benchmark: Dataset, Methods, and
  Essentials.
\newblock In \emph{Proceedings of the IEEE/CVF Winter Conference on
  Applications of Computer Vision}, 1339--1349.

\bibitem[{Li and Hoiem(2016)}]{li2016lwf}
Li, Z.; and Hoiem, D. 2016.
\newblock Learning without Forgetting.
\newblock In \emph{European Conference on Computer Vision}.

\bibitem[{Liu et~al.(2024)Liu, Wang, Kang, and Wang}]{liu2024mole}
Liu, Z.; Wang, H.; Kang, Y.; and Wang, S. 2024.
\newblock Mixture of Low-Rank Experts for Transferable AI-Generated Image
  Detection.
\newblock arXiv:2404.04883.

\bibitem[{Lopez-Paz and Ranzato(2017)}]{lopezpaz2017gem}
Lopez-Paz, D.; and Ranzato, M. 2017.
\newblock Gradient Episodic Memory for Continual Learning.
\newblock In \emph{Advances in Neural Information Processing Systems}.

\bibitem[{Loshchilov and Hutter(2019)}]{loshchilov2019adamw}
Loshchilov, I.; and Hutter, F. 2019.
\newblock Decoupled Weight Decay Regularization.
\newblock In \emph{International Conference on Learning Representations}.

\bibitem[{Lu et~al.(2026)Lu, Fu, Zhao, Xing, Wang, Chen, Zhang, and
  Yu}]{lu2025liteupdate}
Lu, J.; Fu, Z.; Zhao, N.; Xing, L.; Wang, X.; Chen, K.; Zhang, W.; and Yu, N.
  2026.
\newblock LiteUpdate: A Lightweight Framework for Updating AI-Generated Image
  Detectors.
\newblock \emph{IEEE Transactions on Circuits and Systems for Video
  Technology}.

\bibitem[{McDonnell et~al.(2023)McDonnell, Gong, Parvaneh, Abbasnejad, and
  van~den Hengel}]{mcdonnell2023ranpac}
McDonnell, M.~D.; Gong, D.; Parvaneh, A.; Abbasnejad, E.; and van~den Hengel,
  A. 2023.
\newblock RanPAC: Random Projections and Pre-trained Models for Continual
  Learning.
\newblock In \emph{Advances in Neural Information Processing Systems}.

\bibitem[{Moon et~al.(2023)Moon, Park, Kim, and Park}]{moon2023siblurry}
Moon, J.-Y.; Park, K.-H.; Kim, J.~U.; and Park, G.-M. 2023.
\newblock Online Class Incremental Learning on Stochastic Blurry Task Boundary
  via Mask and Visual Prompt Tuning.
\newblock In \emph{Proceedings of the IEEE/CVF International Conference on
  Computer Vision}, 11731--11741.

\bibitem[{Ojha, Li, and Lee(2023)}]{ojha2023universal}
Ojha, U.; Li, Y.; and Lee, Y.~J. 2023.
\newblock Towards Universal Fake Image Detectors that Generalize Across
  Generative Models.
\newblock In \emph{CVPR}.

\bibitem[{Pan et~al.(2023)Pan, Yin, Wei, Lin, Ba, Liu, Wang, Cavallaro, and
  Ren}]{pan2023dfil}
Pan, K.; Yin, Y.; Wei, Y.; Lin, F.; Ba, Z.; Liu, Z.; Wang, Z.; Cavallaro, L.;
  and Ren, K. 2023.
\newblock {DFIL}: Deepfake Incremental Learning by Exploiting Domain-Invariant
  Forgery Clues.
\newblock In \emph{Proceedings of the 31st ACM International Conference on
  Multimedia}, 8035--8046.

\bibitem[{Park et~al.(2026)Park, Park, Cho, and Kim}]{park2026curriculum}
Park, H.; Park, J.; Cho, C.; and Kim, G. 2026.
\newblock Efficient Domain-Incremental Deepfake Detection via Difficulty-Aware
  Curriculum Learning.
\newblock In \emph{CVPR Workshops}, 8693--8703.

\bibitem[{Pellegrini et~al.(2025)Pellegrini, Cozzolino, Pandolfini, Maltoni,
  Ferrara, Verdoliva, Prati, and Ramilli}]{pellegrini2025aigenbench}
Pellegrini, L.; Cozzolino, D.; Pandolfini, S.; Maltoni, D.; Ferrara, M.;
  Verdoliva, L.; Prati, M.; and Ramilli, M. 2025.
\newblock AI-GenBench: A New Ongoing Benchmark for AI-Generated Image
  Detection.
\newblock In \emph{International Joint Conference on Neural Networks}, 1--9.

\bibitem[{Rebuffi et~al.(2017)Rebuffi, Kolesnikov, Sperl, and
  Lampert}]{rebuffi2017icarl}
Rebuffi, S.-A.; Kolesnikov, A.; Sperl, G.; and Lampert, C.~H. 2017.
\newblock iCaRL: Incremental Classifier and Representation Learning.
\newblock In \emph{CVPR}.

\bibitem[{Ricker, Lukovnikov, and Fischer(2024)}]{ricker2024aeroblade}
Ricker, J.; Lukovnikov, D.; and Fischer, A. 2024.
\newblock {AEROBLADE}: Training-Free Detection of Latent Diffusion Images Using
  Autoencoder Reconstruction Error.
\newblock In \emph{CVPR}, 9130--9140.

\bibitem[{Smith et~al.(2023)Smith, Karlinsky, Gutta, Cascante-Bonilla, Kim,
  Arbelle, Panda, Feris, and Kira}]{smith2023codaprompt}
Smith, J.~S.; Karlinsky, L.; Gutta, V.; Cascante-Bonilla, P.; Kim, D.; Arbelle,
  A.; Panda, R.; Feris, R.; and Kira, Z. 2023.
\newblock CODA-Prompt: COntinual Decomposed Attention-Based Prompting for
  Rehearsal-Free Continual Learning.
\newblock In \emph{CVPR}.

\bibitem[{Tan et~al.(2024)Tan, Liu, Zhao, Wei, Gu, Liu, and Wei}]{tan2024npr}
Tan, C.; Liu, H.; Zhao, Y.; Wei, S.; Gu, G.; Liu, P.; and Wei, Y. 2024.
\newblock Rethinking the Up-Sampling Operations in CNN-Based Generative Network
  for Generalizable Deepfake Detection.
\newblock In \emph{CVPR}, 28130--28139.

\bibitem[{Tang et~al.(2025)Tang, He, Li, Wang, Jiang, and
  Zhao}]{tang2025extensible}
Tang, S.; He, P.; Li, H.; Wang, W.; Jiang, X.; and Zhao, Y. 2025.
\newblock Towards Extensible Detection of AI-Generated Images via
  Content-Agnostic Adapter-Based Category-Aware Incremental Learning.
\newblock \emph{IEEE Transactions on Information Forensics and Security}, 20:
  2883--2898.

\bibitem[{Wang et~al.(2026{\natexlab{a}})Wang, Lan, Kang, Zhu, Wang, Zhang, and
  Wang}]{wang2026adaptive}
Wang, H.; Lan, J.; Kang, Y.; Zhu, H.; Wang, W.; Zhang, Z.; and Wang, S.
  2026{\natexlab{a}}.
\newblock Generalizable and Adaptive Continual Learning Framework for
  AI-Generated Image Detection.
\newblock \emph{IEEE Transactions on Multimedia}, 28: 2693--2704.

\bibitem[{Wang et~al.(2026{\natexlab{b}})Wang, Yu, Chen, Gu, Wan, Zhou, and
  Zhang}]{wang2026qafd}
Wang, J.; Yu, Z.; Chen, C.; Gu, L.; Wan, W.; Zhou, J.; and Zhang, W.
  2026{\natexlab{b}}.
\newblock Quality-Guided Forgery Adapter for Generalizable {AIGC} Image
  Detection.
\newblock \emph{IEEE Transactions on Information Forensics and Security}, 21:
  5344--5359.

\bibitem[{Wang et~al.(2026{\natexlab{c}})Wang, Zou, Yu, Ye, Wan, Gu, Zhou, and
  Zhang}]{wang2026sfah}
Wang, J.; Zou, J.; Yu, Z.; Ye, S.; Wan, W.; Gu, L.; Zhou, J.; and Zhang, W.
  2026{\natexlab{c}}.
\newblock Suspicious Frequency Amplified Hybrid Framework for Generalizable
  {AIGC} Image Detection.
\newblock \emph{IEEE Transactions on Information Forensics and Security}, 21:
  7407--7422.

\bibitem[{Wang et~al.(2025)Wang, Xie, Zhang, Su, and Zhu}]{wang2025hidepet}
Wang, L.; Xie, J.; Zhang, X.; Su, H.; and Zhu, J. 2025.
\newblock HiDe-PET: Continual Learning via Hierarchical Decomposition of
  Parameter-Efficient Tuning.
\newblock \emph{IEEE Transactions on Pattern Analysis and Machine
  Intelligence}, 47(8): 6687--6702.

\bibitem[{Wang et~al.(2020)Wang, Wang, Zhang, Owens, and Efros}]{wang2020cnn}
Wang, S.-Y.; Wang, O.; Zhang, R.; Owens, A.; and Efros, A.~A. 2020.
\newblock CNN-Generated Images Are Surprisingly Easy to Spot... for Now.
\newblock In \emph{CVPR}.

\bibitem[{Wang, Hong, and Huang(2025)}]{wang2025caidbenchmark}
Wang, Y.; Hong, X.; and Huang, Z. 2025.
\newblock Benchmark Dataset and Framework for Continual AI-Generated Image
  Detection.
\newblock \emph{Journal of Image and Graphics}, 30(11): 3438--3450.

\bibitem[{Wang et~al.(2026{\natexlab{d}})Wang, Hong, Li, Ma, and
  Huang}]{wang2026dflip}
Wang, Y.; Hong, X.; Li, Y.; Ma, Z.; and Huang, Z. 2026{\natexlab{d}}.
\newblock Linguistic Profiling of Deepfakes: An Open Database for
  Next-Generation Deepfake Detection.
\newblock \emph{Pattern Recognition}, 178: 113395.

\bibitem[{Wang, Huang, and Hong(2022)}]{wang2022sprompt}
Wang, Y.; Huang, Z.; and Hong, X. 2022.
\newblock S-Prompts Learning with Pre-trained Transformers: An Occam's Razor
  for Domain Incremental Learning.
\newblock In \emph{Advances in Neural Information Processing Systems}.

\bibitem[{Wang, Huang, and Hong(2025)}]{wang2025opensdi}
Wang, Y.; Huang, Z.; and Hong, X. 2025.
\newblock {OpenSDI}: Spotting Diffusion-Generated Images in the Open World.
\newblock In \emph{CVPR}, 4291--4301.

\bibitem[{Wang et~al.(2026{\natexlab{e}})Wang, Huang, Su, Pr{\"u}gel-Bennett,
  and Hong}]{wang2026pennywise}
Wang, Y.; Huang, Z.; Su, Z.; Pr{\"u}gel-Bennett, A.; and Hong, X.
  2026{\natexlab{e}}.
\newblock Penny-Wise and Pound-Foolish in AI-Generated Image Detection.
\newblock \emph{IEEE Transactions on Pattern Analysis and Machine
  Intelligence}, 48(7): 7707--7719.

\bibitem[{Wang et~al.(2023{\natexlab{a}})Wang, Ma, Huang, Wang, Su, and
  Hong}]{wang2023isolation}
Wang, Y.; Ma, Z.; Huang, Z.; Wang, Y.; Su, Z.; and Hong, X. 2023{\natexlab{a}}.
\newblock Isolation and Impartial Aggregation: A Paradigm of Incremental
  Learning without Interference.
\newblock In \emph{Proceedings of the AAAI Conference on Artificial
  Intelligence}, volume~37, 10209--10217.

\bibitem[{Wang et~al.(2023{\natexlab{b}})Wang, Bao, Zhou, Wang, Hu, Chen, and
  Li}]{wang2023dire}
Wang, Z.; Bao, J.; Zhou, W.; Wang, W.; Hu, H.; Chen, H.; and Li, H.
  2023{\natexlab{b}}.
\newblock DIRE for Diffusion-Generated Image Detection.
\newblock In \emph{Proceedings of the IEEE/CVF International Conference on
  Computer Vision}.

\bibitem[{Wang et~al.(2022{\natexlab{a}})Wang, Zhang, Ebrahimi, Sun, Zhang,
  Lee, Ren, Su, Perot, Dy, and Pfister}]{wang2022dualprompt}
Wang, Z.; Zhang, Z.; Ebrahimi, S.; Sun, R.; Zhang, H.; Lee, C.-Y.; Ren, X.; Su,
  G.; Perot, V.; Dy, J.; and Pfister, T. 2022{\natexlab{a}}.
\newblock DualPrompt: Complementary Prompting for Rehearsal-Free Continual
  Learning.
\newblock In \emph{European Conference on Computer Vision}.

\bibitem[{Wang et~al.(2022{\natexlab{b}})Wang, Zhang, Lee, Zhang, Sun, Ren, Su,
  Perot, Dy, and Pfister}]{wang2022l2p}
Wang, Z.; Zhang, Z.; Lee, C.-Y.; Zhang, H.; Sun, R.; Ren, X.; Su, G.; Perot,
  V.; Dy, J.; and Pfister, T. 2022{\natexlab{b}}.
\newblock Learning to Prompt for Continual Learning.
\newblock In \emph{CVPR}.

\bibitem[{Wei, Li, and Marculescu(2025)}]{wei2025onlinelora}
Wei, X.; Li, G.; and Marculescu, R. 2025.
\newblock Online-LoRA: Task-Free Online Continual Learning via Low Rank
  Adaptation.
\newblock In \emph{Proceedings of the IEEE/CVF Winter Conference on
  Applications of Computer Vision}.

\bibitem[{Wu et~al.(2025)Wu, Piao, Huang, Wang, Li, Pfister, Meng, Ma, and
  Wei}]{wu2025sdlora}
Wu, Y.; Piao, H.; Huang, L.-K.; Wang, R.; Li, W.; Pfister, H.; Meng, D.; Ma,
  K.; and Wei, Y. 2025.
\newblock {SD-LoRA}: Scalable Decoupled Low-Rank Adaptation for Class
  Incremental Learning.
\newblock In \emph{International Conference on Learning Representations}.

\bibitem[{Yan et~al.(2026)Yan, Sun, Zhou, Li, Wang, and
  Zhong}]{yan2026flyprompt}
Yan, H.; Sun, G.; Zhou, K.; Li, Q.; Wang, L.; and Zhong, Y. 2026.
\newblock FlyPrompt: Brain-Inspired Random-Expanded Routing with
  Temporal-Ensemble Experts for General Continual Learning.
\newblock In \emph{International Conference on Learning Representations}.

\bibitem[{Ye and Bors(2022)}]{ye2022oddl}
Ye, F.; and Bors, A.~G. 2022.
\newblock Task-Free Continual Learning via Online Discrepancy Distance
  Learning.
\newblock In \emph{Advances in Neural Information Processing Systems},
  volume~35, 23675--23688.

\bibitem[{Ye and Bors(2025)}]{ye2025demd}
Ye, F.; and Bors, A.~G. 2025.
\newblock Online Task-Free Continual Learning via Dynamic Expansionable Memory
  Distribution.
\newblock In \emph{CVPR}, 20512--20522.

\bibitem[{Zhu et~al.(2024)Zhu, Majzoubi, Jain, and Choromanska}]{zhu2024tame}
Zhu, H.; Majzoubi, M.; Jain, A.; and Choromanska, A. 2024.
\newblock {TAME}: Task Agnostic Continual Learning Using Multiple Experts.
\newblock In \emph{CVPR Workshops}, 4139--4148.

\bibitem[{Zhu et~al.(2026)Zhu, Ma, Wang, Song, Wang, and Hong}]{zhu2026iae}
Zhu, Z.; Ma, Z.; Wang, Y.; Song, Y.; Wang, Y.; and Hong, X. 2026.
\newblock Sample-Aware Knowledge Association and Enhancement for
  Open-Vocabulary Continual Learning.
\newblock \emph{International Journal of Computer Vision}, 134(7): 332.

\bibitem[{Zou et~al.(2026)Zou, Wang, Lu, Lai, Luo, and Yu}]{zou2026e2genf}
Zou, J.; Wang, J.; Lu, K.; Lai, Y.; Luo, K.; and Yu, Z. 2026.
\newblock {E\textsuperscript{2}GenF}: Universal {AIGC} Image Detection Based on
  Edge Enhanced Generalizable Features.
\newblock \emph{Pattern Recognition Letters}, 200: 74--80.

\end{thebibliography}

\begin{thebibliography}{16}
\providecommand{\natexlab}[1]{#1}

\bibitem[{Azizpour et~al.(2024)Azizpour, Nguyen, Shrestha, Xu, Kim, and
  Stamm}]{supp-azizpour2024e3}
Azizpour, A.; Nguyen, T.~D.; Shrestha, M.; Xu, K.; Kim, E.; and Stamm, M.~C.
  2024.
\newblock {E3}: Ensemble of Expert Embedders for Adapting Synthetic Image
  Detectors to New Generators Using Limited Data.
\newblock In \emph{Proceedings of the IEEE/CVF Conference on Computer Vision
  and Pattern Recognition Workshops}, 4334--4344.

\bibitem[{Chen et~al.(2024)Chen, Zeng, Yang, and Yang}]{supp-chen2024drct}
Chen, B.; Zeng, J.; Yang, J.; and Yang, R. 2024.
\newblock {DRCT}: Diffusion Reconstruction Contrastive Training towards
  Universal Detection of Diffusion Generated Images.
\newblock In \emph{Proceedings of the 41st International Conference on Machine
  Learning}, volume 235 of \emph{Proceedings of Machine Learning Research},
  7621--7639.

\bibitem[{Dosovitskiy et~al.(2021)Dosovitskiy, Beyer, Kolesnikov, Weissenborn,
  Zhai, Unterthiner, Dehghani, Minderer, Heigold, Gelly, Uszkoreit, and
  Houlsby}]{supp-dosovitskiy2021vit}
Dosovitskiy, A.; Beyer, L.; Kolesnikov, A.; Weissenborn, D.; Zhai, X.;
  Unterthiner, T.; Dehghani, M.; Minderer, M.; Heigold, G.; Gelly, S.;
  Uszkoreit, J.; and Houlsby, N. 2021.
\newblock An Image Is Worth 16x16 Words: Transformers for Image Recognition at
  Scale.
\newblock In \emph{International Conference on Learning Representations}.

\bibitem[{Epstein et~al.(2023)Epstein, Jain, Wang, and
  Zhang}]{supp-epstein2023online}
Epstein, D.~C.; Jain, I.; Wang, O.; and Zhang, R. 2023.
\newblock Online Detection of AI-Generated Images.
\newblock In \emph{Proceedings of the IEEE/CVF International Conference on
  Computer Vision Workshops}.

\bibitem[{He et~al.(2021)He, Gan, Chen, Zhou, Yin, Song, Sheng, Shao, and
  Liu}]{supp-he2021forgerynet}
He, Y.; Gan, B.; Chen, S.; Zhou, Y.; Yin, G.; Song, L.; Sheng, L.; Shao, J.;
  and Liu, Z. 2021.
\newblock {ForgeryNet}: A Versatile Benchmark for Comprehensive Forgery
  Analysis.
\newblock In \emph{Proceedings of the IEEE/CVF Conference on Computer Vision
  and Pattern Recognition}, 4360--4369.

\bibitem[{Hu et~al.(2026)Hu, Cheng, Zhang, Xie, and Yin}]{supp-hu2025saido}
Hu, Y.; Cheng, Y.; Zhang, Y.; Xie, Y.; and Yin, Z. 2026.
\newblock SAIDO: Generalizable Detection of AI-Generated Images via Scene-Aware
  and Importance-Guided Dynamic Optimization in Continual Learning.
\newblock In \emph{Proceedings of the IEEE/CVF Conference on Computer Vision
  and Pattern Recognition}, 3876--3886.

\bibitem[{Livernoche et~al.(2025)Livernoche, Arodi, Musulan, Yang, Salvail,
  Caron, Godbout, and Rabbany}]{supp-livernoche2025openfake}
Livernoche, V.; Arodi, A.; Musulan, A.; Yang, Z.; Salvail, A.; Caron, G.~M.;
  Godbout, J.-F.; and Rabbany, R. 2025.
\newblock {OpenFake}: An Open Dataset and Platform Toward Large-Scale Deepfake
  Detection.
\newblock arXiv:2509.09495.

\bibitem[{Loshchilov and Hutter(2019)}]{supp-loshchilov2019adamw}
Loshchilov, I.; and Hutter, F. 2019.
\newblock Decoupled Weight Decay Regularization.
\newblock In \emph{International Conference on Learning Representations}.

\bibitem[{Pellegrini et~al.(2025)Pellegrini, Cozzolino, Pandolfini, Maltoni,
  Ferrara, Verdoliva, Prati, and Ramilli}]{supp-pellegrini2025aigenbench}
Pellegrini, L.; Cozzolino, D.; Pandolfini, S.; Maltoni, D.; Ferrara, M.;
  Verdoliva, L.; Prati, M.; and Ramilli, M. 2025.
\newblock AI-GenBench: A New Ongoing Benchmark for AI-Generated Image
  Detection.
\newblock In \emph{International Joint Conference on Neural Networks}, 1--9.

\bibitem[{T{\^a}n{\c{t}}aru, Onea{\c{t}}a, and
  Onea{\c{t}}a(2024)}]{supp-tantaru2024dolos}
T{\^a}n{\c{t}}aru, D.-C.; Onea{\c{t}}a, E.; and Onea{\c{t}}a, D. 2024.
\newblock Weakly-Supervised Deepfake Localization in Diffusion-Generated
  Images.
\newblock In \emph{Proceedings of the IEEE/CVF Winter Conference on
  Applications of Computer Vision}, 6258--6268.

\bibitem[{Wang et~al.(2026{\natexlab{a}})Wang, Lan, Kang, Zhu, Wang, Zhang, and
  Wang}]{supp-wang2026adaptive}
Wang, H.; Lan, J.; Kang, Y.; Zhu, H.; Wang, W.; Zhang, Z.; and Wang, S.
  2026{\natexlab{a}}.
\newblock Generalizable and Adaptive Continual Learning Framework for
  AI-Generated Image Detection.
\newblock \emph{IEEE Transactions on Multimedia}, 28: 2693--2704.

\bibitem[{Wang et~al.(2025)Wang, Duan, Wang, Jia, Yang, Zhu, Zhao, Qian, Xing,
  Zhai, and Min}]{supp-wang2025dfbench}
Wang, J.; Duan, H.; Wang, J.; Jia, Z.; Yang, W.~Y.; Zhu, X.; Zhao, Y.; Qian,
  J.; Xing, Y.; Zhai, G.; and Min, X. 2025.
\newblock {DFBench}: Benchmarking Deepfake Image Detection Capability of Large
  Multimodal Models.
\newblock arXiv:2506.03007.

\bibitem[{Wang et~al.(2020)Wang, Wang, Zhang, Owens, and Efros}]{supp-wang2020cnn}
Wang, S.-Y.; Wang, O.; Zhang, R.; Owens, A.; and Efros, A.~A. 2020.
\newblock CNN-Generated Images Are Surprisingly Easy to Spot... for Now.
\newblock In \emph{Proceedings of the IEEE/CVF Conference on Computer Vision
  and Pattern Recognition}.

\bibitem[{Wang et~al.(2026{\natexlab{b}})Wang, Hong, Li, Ma, and
  Huang}]{supp-wang2026dflip}
Wang, Y.; Hong, X.; Li, Y.; Ma, Z.; and Huang, Z. 2026{\natexlab{b}}.
\newblock Linguistic Profiling of Deepfakes: An Open Database for
  Next-Generation Deepfake Detection.
\newblock \emph{Pattern Recognition}, 178: 113395.

\bibitem[{Yan et~al.(2024)Yan, Yao, Chen, Zhao, Fu, Zhu, Luo, Wang, Ding, Wu,
  and Yuan}]{supp-yan2024df40}
Yan, Z.; Yao, T.; Chen, S.; Zhao, Y.; Fu, X.; Zhu, J.; Luo, D.; Wang, C.; Ding,
  S.; Wu, Y.; and Yuan, L. 2024.
\newblock {DF40}: Toward Next-Generation Deepfake Detection.
\newblock In \emph{Advances in Neural Information Processing Systems},
  volume~37.

\bibitem[{Zhu et~al.(2023)Zhu, Chen, Yan, Huang, Lin, Li, Tu, Hu, Hu, and
  Wang}]{supp-zhu2023genimage}
Zhu, M.; Chen, H.; Yan, Q.; Huang, X.; Lin, G.; Li, W.; Tu, Z.; Hu, H.; Hu, J.;
  and Wang, Y. 2023.
\newblock GenImage: A Million-Scale Benchmark for Detecting AI-Generated Image.
\newblock In \emph{Advances in Neural Information Processing Systems}.

\end{thebibliography}
\end{document}